\ifx\XeTeXversion\undefined\pdfoutput=1\fi
\documentclass{article}

\usepackage[utf8]{inputenc}
\usepackage[T1]{fontenc}
\usepackage{microtype}
\usepackage{graphicx}
\usepackage{subcaption}
\usepackage{booktabs}
\usepackage{amsfonts, amsmath, amssymb, amsthm}
\usepackage{multirow}
\usepackage{xcolor}
\usepackage{url}
\usepackage{placeins}
\usepackage{hyperref}

\newif\ifpreprint
\preprinttrue
\ifpreprint
  \usepackage[preprint]{icml2027}
  \hypersetup{pdfsubject={Preprint}}
\else
  \usepackage{icml2027}
\fi

\newtheorem{proposition}{Proposition}
\allowdisplaybreaks[2]

\makeatletter
\renewcommand\section{\@startsection{section}{1}{\z@}{-0.085in}{0.012in}{\large\bf\raggedright}}
\renewcommand\subsection{\@startsection{subsection}{2}{\z@}{-0.068in}{0.006in}{\normalsize\bf\raggedright}}
\renewcommand\subsubsection{\@startsection{subsubsection}{3}{\z@}{-0.055in}{0.006in}{\normalsize\sc\raggedright}}
\makeatother
\AtBeginDocument{%
  \setlength{\parskip}{4.30pt plus 0pt minus 0.3pt}%
  \setlength{\abovedisplayskip}{5.2pt plus 0.8pt minus 0.8pt}%
  \setlength{\belowdisplayskip}{5.2pt plus 0.8pt minus 0.8pt}%
  \setlength{\jot}{2.8pt}%
}

\icmltitlerunning{DiffAR: Intra-Block Autoregressive Decoding}

\begin{document}

\twocolumn[
\icmltitle{DiffAR: Intra-Block Autoregressive Decoding for Efficient Diffusion Language Models}

\icmlsetsymbol{equal}{*}

\begin{icmlauthorlist}
\icmlauthor{Peng Xu}{equal,hfm}
\icmlauthor{Jingwei Zhang}{equal,hfm}
\icmlauthor{Jiacheng Sun}{hfm}
\end{icmlauthorlist}

\icmlaffiliation{hfm}{Huawei Foundation Model Department}
\icmlcorrespondingauthor{Jiacheng Sun}{sunjiacheng1@huawei.com}

\icmlkeywords{diffusion language models, autoregressive decoding, efficient inference}

\vskip 0.42in
]
\printAffiliationsAndNotice{\icmlEqualContribution}

\begin{abstract}
Masked diffusion language models parallelize generation across positions, yet trail autoregressive models at equal training tokens and degrade when emitting multiple tokens per step. Both costs stem from known properties: masked-diffusion training averages the autoregressive loss over all decoding orders, and parallel emission errs by at least its conditional multi-information. We introduce DiffAR to separate encoding from emission within an autoregressive architecture. A bidirectional encoder represents each masked block in parallel, and a causal decoder emits tokens sequentially under a dual-stream objective pairing denoising with exact next-token supervision. At 1B, DiffAR matches GPT-1B on a six-task average while decoding $1.97\times$ faster under block refresh, and token refresh on the same weights outperforms it. At 16B and equal tokens, this lead transfers across pretraining and midtraining, except for a pretraining MMLU deficit that midtraining closes while bringing block refresh to six-task parity with the autoregressive baseline. Separating parallel encoding from exact emission lets one model trade test-time compute for accuracy.
\end{abstract}
\section{Introduction}
\label{sec:intro}

\begin{figure*}[t]
    \centering
    \includegraphics[width=1.0\textwidth]{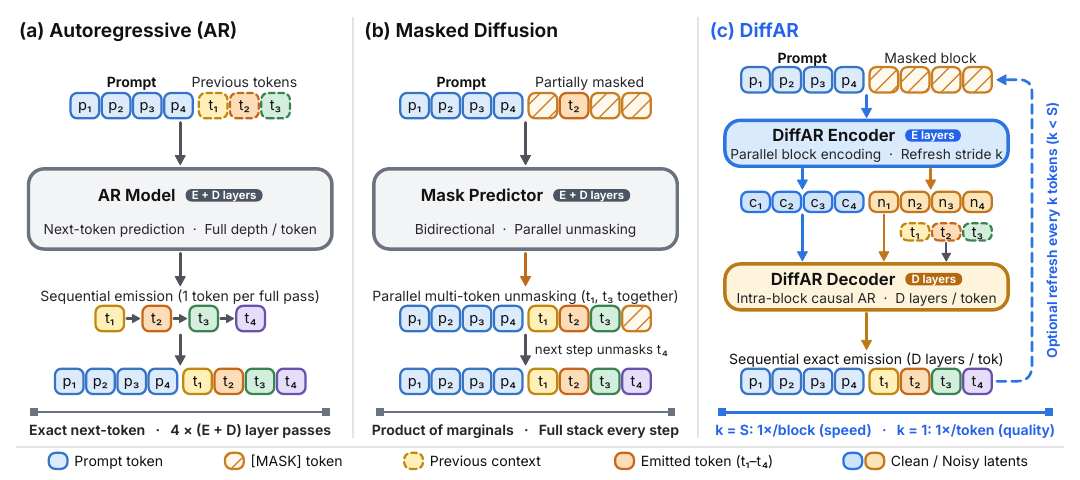}
    \caption{\textbf{DiffAR splits an AR model's layers between parallel block encoding and exact autoregressive emission.} Panels~(a, b) contrast full-depth AR with multi-token masked diffusion; panel~(c) runs DiffAR's encoder every $k\in\{1,\dots,S\}$ tokens within blocks of size $S$ and decodes sequentially.}
    \label{fig:paradigm}
\end{figure*}

Autoregressive (AR) language models run every layer for each new token to update a context that grew by one position. We ask whether, keeping the same layers and training recipe, context encoding can be amortized across a token block without altering the exact output distribution that makes AR models strong.

Masked diffusion language models~\citep{austin2021d3pm,sahoo2024mdlm,lou2024sedd,shi2024simplified,ye2025dream,nie2025llada} and blockwise variants~\citep{arriola2025bd3lm,han2023ssdlm} instead predict many positions per pass. Parallel generation pays twice. It trails AR accuracy at equal training tokens~\citep{cheng2025sdar} and degrades further as each step emits more tokens~\citep{nie2025llada}. Holding the architecture, corpus, and exact autoregressive sampler fixed at 1B (\S\ref{sec:res-conditioning}) reproduces this gap on the six-task average: every denoising-only variant remains below GPT-1B, consistent with \citet{cheng2025sdar}.

Two structural properties explain these losses. Although the chain rule holds for every decoding order~\citep{uria2013deep,hoogeboom2022ardm}, the masked-diffusion loss averages the AR loss across all orders~\citep{ou2024your,shi2024simplified}, forcing one finite network to fit exponentially many factorizations while sampling follows one. Multi-token emission adds a second error, replacing the joint conditional with a product of marginals bounded below by conditional multi-information~\citep{watanabe1960information}. That independence error lives strictly inside parallel emission. Parallel mask-conditioned computation therefore belongs in \emph{encoding}, where no distribution is sampled, whereas token \emph{emission} must follow one exact AR factorization.

\emph{DiffAR} realizes this split inside one model. A bidirectional encoder represents the prefix and masked block slots in parallel (Figure~\ref{fig:paradigm}(c)), and a causal decoder emits tokens left to right from prefix embeddings and encoder latents. Training fuses clean and masked text under blockwise masks (Figure~\ref{fig:arch}) with a dual-stream objective (\S\ref{sec:method-objective}) pairing denoising and exact next-token loss~\citep{arriola2025bd3lm,arriola2025e2d2}. Random masking exposes arbitrary reveal subsets, so one checkpoint supports any stride $k\in\{1,\dots,S\}$ within block size $S$, from \emph{block refresh} ($k{=}S$) to \emph{token refresh} ($k{=}1$).

Controlled 1B and 16B comparisons share architecture, tokens, and recipe with AR baselines (\S\ref{sec:results}). At 1B, block refresh matches GPT-1B nearly $2\times$ faster while smaller strides improve accuracy smoothly. At 16B, token-refresh gains hold across pretraining and midtraining; midtraining closes MMLU and brings block refresh to six-task parity.

Our contributions are:
\vspace{-7pt}
\begin{enumerate}
    \setlength{\itemsep}{1.5pt}
    \setlength{\parskip}{0pt}
    \setlength{\parsep}{0pt}
    \item We tie the masked diffusion gap to order-averaged training and a marginal entropy ceiling. Strided split-stack AR emission bypasses that ceiling while resetting encoder staleness (\S\ref{sec:analysis}).
    \item We propose DiffAR, pairing parallel masked-block encoding with exact sequential decoding so one checkpoint trades test-time refresh stride for accuracy along a smooth frontier (\S\ref{sec:method}).
    \item We validate DiffAR at 1B and 16B against equal-token AR baselines. Block refresh matches quality ($1.97\times$ faster at 1B), while token refresh leads six-task and GSM8K scores and closes MMLU after midtraining (\S\ref{sec:results}).
\end{enumerate}

\section{The Masked Objective and Parallel Emission}
\label{sec:analysis}

Two properties of masked diffusion govern where parallelism can be spent: its loss averages over decoding orders~\citep{hoogeboom2022ardm,ou2024your,shi2024simplified}, and parallel emission incurs conditional multi-information~\citep{watanabe1960information}. For sequence $x$ of length $L$ and condition $c$, the chain rule holds for every one of the $L!$ permutations $\sigma\in\Pi$ of the $L$ positions~\citep{uria2013deep,hoogeboom2022ardm,shih2022training}:
\begin{equation}
p(x \mid c) = \prod_{j=1}^{L} p\big(x_{\sigma(j)} \mid x_{\sigma(1:j-1)}, c\big), \quad \sigma \in \Pi.
\label{eq:any-order}
\end{equation}
Every permutation yields an exact factorization of the same joint, so decoding order is a modeling choice.

\subsection{Order Averaging in the Masked Objective}
\label{sec:analysis-loss}

Masked diffusion commits to no order during training. Under $t\sim\mathcal{U}(0,1)$ and independent masking at rate $t=1-s_t$, a pattern with $u$ visible tokens is the length-$u$ prefix of a uniform random order. This any-order view holds for absorbing diffusion~\citep{hoogeboom2022ardm,shi2024simplified,ou2024your,zheng2024masked}, motivating order reweighting~\citep{shih2022training}. With $\ell_\theta(i,U)={-}\log p_\theta(x_i\mid x_U,c)$, $\sigma\sim\mathrm{Unif}(\Pi)$, and masked/visible sets $M_t,\bar M_t$ at rate $t$, the masked diffusion language model (MDLM) loss is
\begin{equation}
\begin{aligned}
&\mathcal{L}_{\mathrm{MDLM}}(\theta) \\
&\;= \mathbb{E}_{t,x,c,M_t}\Big[\tfrac{1}{tL}{\textstyle\sum_{i\in M_t}} {-}\log p_\theta(x_i{\,\mid\,}x_{\bar M_t},c)\Big] \\
&\;= \mathbb{E}_{x,c,\sigma}\Big[\tfrac{1}{L}{\textstyle\sum_{j=1}^{L}}\,\ell_\theta\big(\sigma(j),\sigma(1{:}j{-}1)\big)\Big].
\end{aligned}
\label{eq:order-avg}
\end{equation}
For a time-agnostic predictor, the $1/t$ schedule weight yields uniform per-step coefficients; schedule invariance and the $t$-conditioned extension appear in Appendix~\ref{app:order-avg}. All orders share the same global optimum~\citep{xue2025any}, so infinite capacity loses nothing. A finite network, however, must fit all $L!$ factorizations at once while sampling follows one path. Consistent with~\citet{cheng2025sdar}, we conjecture that order averaging accounts for masked diffusion's equal-token deficit.

\subsection{Parallel Emission and Multi-Information}
\label{sec:analysis-parallel}

Emitting $P{>}1$ positions $M$ jointly given visible context $U$ replaces $p_M=p(x_M\mid x_U)$ with a marginal product $\prod_{i\in M}\hat p_i(x_i\mid x_U)$. Writing $p_i=p(x_i\mid x_U)$, the error decomposes as~\citep{watanabe1960information}
\begin{equation}
\begin{aligned}
\mathrm{KL}\big(p_M \,\|\, {\textstyle\prod_{i\in M}}\,\hat p_i\big)
&= I(x_M \mid x_U) \\
&\quad + {\textstyle\sum_{i\in M}}\,\mathrm{KL}(p_i \,\|\, \hat p_i),
\end{aligned}
\label{eq:multi-info}
\end{equation}
where conditional multi-information $I(x_M\mid x_U)\ge 0$ vanishes only under conditional independence given $x_U$.

For a length-$S$ block $X_{1:S}\sim p(\cdot\mid c)$ (with $c$ implicit below), Proposition~\ref{prop:kl-decomp} examines the one-step full-block parallel emission ceiling against DiffAR. A one-step predictor $q^{\mathrm{par}}_\theta$ predicts slot $i$ without $X_{<i}$, so its optimal factor is the marginal $m_i(x_i)=p(x_i\mid c)$. Multi-step diffusion with $P\in\{2,\dots,8\}$ tokens per pass shrinks $M$ across steps, yet every unverified factorized $P{>}1$ step still pays its revealed-set conditional multi-information (generalized in Appendix~\ref{app:prop1-proof}). DiffAR (\S\ref{sec:method}) instead refreshes its encoder every $k\in\{1,\dots,S\}$ tokens while its causal decoder conditions on $X_{<i}$ and defines an exact AR factor $q^{(k)}_\phi$ that matches $q^{(1)}_\phi$ at every refresh anchor $(i{-}1)\bmod k=0$.

\begin{table*}[t]
\centering
\caption{\textbf{DiffAR separates parallel block encoding from exact sequential decoding, amortizing the encoder over $S$.} Matched depth $E{+}D$ ($P{>}1$ for parallel decoders). Layer passes/token excludes wall-clock cost (Appendix~\ref{app:cost}); DiffAR shows block refresh ($k{=}S$).}
\label{tab:related-comp}
\small
\setlength{\tabcolsep}{2.5pt}
\begin{tabular*}{\textwidth}{@{\extracolsep{\fill}}lllll@{}}
\toprule
Paradigm & Stack \& Attention & Emission & KV Cache & Layer Passes / Token \\
\midrule
Autoregressive (GPT) & Single ($E{+}D$), causal & Sequential ($P{=}1$, exact) & Full stack & $E + D$ \\
Masked Diffusion (MDLM) & Single ($E{+}D$), bidir.\ full & Parallel ($P{>}1$, approx.) & Approx.\ only & $(E+D)/P$ \\
Block Diffusion / SDAR & Single ($E{+}D$), bidir.\ block & Parallel ($P{>}1$, approx.) & Prefix blocks & $(E+D)/P$ \\
E2D2 & Split ($E$ enc., $D$ bidir.\ dec.) & Parallel ($P{>}1$, approx.) & Encoder prefix & $E/S + D/P$ \\
\textbf{DiffAR} & Split ($E$ enc., $D$ causal dec.) & Sequential ($P{=}1$, exact) & Encoder + block dec. & $E/S + D$ \\
\bottomrule
\end{tabular*}
\end{table*}

\vspace{5pt}
\begin{proposition}[Parallel marginal ceiling vs.\ strided split-\mbox{stack} emission]
\label{prop:kl-decomp}
At each block offset $i\in\{1,\dots,S\}$, parallel factor $q_{\theta,i}(X_i)$ and DiffAR's stride-$k$ causal factor $q^{(k)}_{\phi,i}(X_i\mid X_{<i})$ satisfy
{\setlength{\abovedisplayskip}{8.5pt}\setlength{\belowdisplayskip}{8.5pt}%
\begin{flalign}
\mathbb{E}_p[-\log q_{\theta,i}] &= H(X_i \mid X_{<i}) + I(X_i; X_{<i}) & \nonumber \\
&\quad + \mathrm{KL}(m_i \,\|\, q_{\theta,i}), & \nonumber \\
\mathbb{E}_p[-\log q^{(k)}_{\phi,i}] &= H(X_i \mid X_{<i}) + g_i + \Delta_{\mathrm{stale}}(i,k), &
\label{eq:strided-decomp}
\end{flalign}}%
where $H(X_i\mid X_{<i}) + I(X_i; X_{<i}) = H(m_i)$ bounds parallel cross entropy from below regardless of model capacity, $g_i \ge 0$ is the token-refresh KL gap, and $\Delta_{\mathrm{stale}}(i, k)$ is the excess staleness log-loss, vanishing whenever $(i{-}1)\bmod k = 0$ (proof in Appendix~\ref{app:prop1-proof}).
\end{proposition}

Stride-$k$ emission falls strictly below the marginal ceiling $H(m_i)$ whenever $g_i+\Delta_{\mathrm{stale}}(i,k)<I(X_i;X_{<i})$. Instead of mitigating $I(X_i;X_{<i})$ via correlated objectives~\citep{draxler2026plm} or adaptive orders~\citep{ni2026flexibility}, DiffAR removes it via sequential emission and confines staleness to encoder latents (Figure~\ref{fig:kl-decomp}, \S\ref{sec:res-kl-decomp}).

\subsection{A Design Rule for Encoding and Emission}
\label{sec:analysis-rule}

Equations~\eqref{eq:order-avg} and~\eqref{eq:strided-decomp} separate two roles. Bidirectional mask-conditioned attention suits \emph{encoding}: it outputs continuous latents without hitting $H(m_i)$, and random masks expose the decoder to arbitrary reveal subsets for any stride $k\in\{1,\dots,S\}$ (\S\ref{sec:method-inference}). Token \emph{emission} must instead execute one exact left-to-right AR factorization (Table~\ref{tab:related-comp}). This split explains why DiffAR avoids masked-diffusion degradation relative to AR; surpassing AR downstream comes empirically from pairing masked encoding with clean-stream supervision $\mathcal{L}_c$ (\S\ref{sec:method-objective}, \S\ref{sec:discussion}).

\section{Related Work}
\label{sec:related}

Masked diffusion language models iteratively denoise partially masked text. Absorbing~\citep{austin2021d3pm} and embedding-space~\citep{li2022diffusionlm} formulations led to score entropy~\citep{lou2024sedd} and simplified masked cross-entropy training in MDLM and MD4~\citep{sahoo2024mdlm,shi2024simplified}, scaling to LLaDA~\citep{nie2025llada}, Dream 7B~\citep{ye2025dream}, and blockwise SSD-LM~\citep{han2023ssdlm} with AR-like scaling laws~\citep{nie2024scaling}. Order-agnostic AR~\citep{uria2013deep,shih2022training} and autoregressive diffusion~\citep{hoogeboom2022ardm} establish the order-averaged objective~\citep{shi2024simplified,ou2024your,zheng2024masked}; learning depends on order~\citep{xue2025any,kim2025train}, and adaptive orders can skip uncertain tokens~\citep{ni2026flexibility}. Eso-LMs~\citep{sahoo2025esoteric} achieve exact likelihoods and KV caching across all $E{+}D$ layers ($E$ encoder and $D$ decoder layers; \S\ref{sec:method}), while competitive any-order AR models require two-stream attention~\citep{pynadath2026why}. DiffAR instead averages over masked right-context patterns only during encoding and emits strictly left to right. Unlike prior comparisons using separately trained references~\citep{nie2025llada} or AR-initialized adaptations~\citep{ye2025dream,gong2024scalingdiffugpt,nie2024scaling}, our AR baselines share DiffAR's architecture and training recipe (\S\ref{sec:setup}).

Single-stack parallel methods either accept independence errors or repair them at full depth. Block Diffusion~\citep{arriola2025bd3lm} denoises blocks in parallel, while parallel language models~\citep{draxler2026plm} route dependencies through latent variables. Acceleration methods increase tokens per step via KV reuse and confidence decoding~\citep{wu2025fastdllm,wu2025fastdllmv2}, speculative decoding~\citep{leviathan2023fast}, multi-token prediction~\citep{gloeckle2024multitoken}, set-block decoding~\citep{gat2025setblock}, auto-parallel decoding~\citep{liu2024apar}, or blockwise attention~\citep{liu2023blockwise}. All execute the full network depth per step and, except lossless speculative decoding, lose exact likelihoods. Multiscale AR models such as MEGABYTE~\citep{yu2023megabyte} and Block Transformer~\citep{ho2024blocktransformer} pool prefix blocks into global representations to accelerate local decoding, but fix stride at $k{=}S$ and incur compression loss. DiffAR keeps token-resolution masked slots with dual-stream supervision, matching or beating dense AR while supporting any stride $k\in\{1,\dots,S\}$ on one checkpoint. DiffAR requires no draft verification and remains compatible with speculative decoding inside its decoder.

Encoder--decoder splitting originates in T5~\citep{raffel2020t5}, whose decoder still uses full depth. E2D2~\citep{arriola2025e2d2} is our direct predecessor, pairing a clean-context encoder with a lightweight denoising decoder. SDAR~\citep{cheng2025sdar} is the closest hybrid, AR across blocks with parallel block diffusion and remasking, converted from a pretrained AR model via 30--50B continued-training tokens. Both decode blocks in parallel, whereas DiffAR decodes sequentially. Even at $P{=}1$ ($E/S{+}D$ serial passes), E2D2's bidirectional decoder processes all $S$ queries without an intra-block KV cache under order-averaged training. DiffAR instead caches in-block states (1 query/step) under one left-to-right factorization. Other hybrids mix noise levels~\citep{chen2024diffusionforcing,wang2025fasterthanar}, combine slotwise diffusion with an AR head~\citep{li2025refusion}, split by modality or head~\citep{zhou2024transfusion,li2024mar}, or pursue industrial high-speed diffusion~\citep{song2025seeddiffusion}. DiffAR is, to our knowledge, the first to pair masked-block encoding with strictly AR intra-block decoding (Table~\ref{tab:related-comp}). Unlike parallel block decoders whose speedup decays when confidence thresholds fall back to single-token steps, DiffAR fixes its serial layer passes per token deterministically at $E/k{+}D$. It also retains exact intra-block KV caching without approximate reuse drift and preserves exact likelihood evaluation (\S\ref{sec:method-inference}).

\section{Method}
\label{sec:method}

DiffAR implements \S\ref{sec:analysis-rule} with two stacks: a bidirectional masked-block encoder and a causal intra-block decoder that emits each token sequentially through its noisy stream.

\noindent\textbf{Notation.}\enspace Sequence $x_{1:L}$ ($i,j,r\in\{1,\dots,L\}$) splits into $N_B=L/S$ blocks of size $S$, with block index $b_r=\lfloor(r-1)/S\rfloor$. The $E{+}D$ layers split into $E$ encoder and $D$ decoder layers ($E/D$). We write $\mathrm{emb}(p)$ for embeddings of prefix $p$ ($x$ in training; emitted tokens at inference), $H_c,H_n$ for clean and noisy encoder latents, and $t\in(0,1)$ for diffusion time ($s_t=1-t$).

\subsection{Architecture and Stream Visibility}
\label{sec:method-arch}\label{sec:method-masks}

\begin{figure*}[t]
    \centering
    \includegraphics[width=1.0\textwidth]{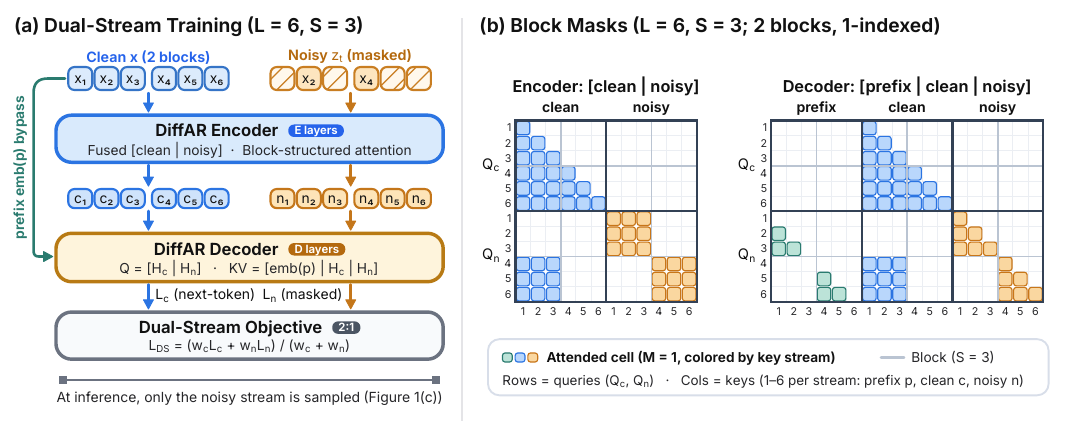}\par\vspace{-3pt}
    \caption{\textbf{DiffAR trains a two-stream encoder and three-stream decoder under block-structured attention masks.} (a)~Dual-stream training ($L{=}6,S{=}3$) bypasses prefix embeddings into decoder K/Vs under the dual-stream objective (Eq.~\ref{eq:ds-loss}). (b)~Exact masks for two blocks (Appendix Table~\ref{tab:masks}).}
    \label{fig:arch}
\end{figure*}

Blocks are corrupted independently in training and generated left to right at inference (Figure~\ref{fig:arch}). The $E$-layer encoder processes fused clean and masked streams $[x\mid z_t]$ in one pass, returning $H_c,H_n$. Each of the $D$ decoder layers runs fused attention over three streams with no separate cross-attention: queries $Q=[H_c\mid H_n]$ attend keys/values $KV=[\mathrm{emb}(p)\mid H_c\mid H_n]$. All streams share rotary indices $1,\dots,L$.

Appendix Table~\ref{tab:masks} gives the exact stream-visibility predicates shared across layers (recurrence, compression, and backend parity in Appendix~\ref{app:masks}). Clean queries attend only to clean keys token-causally ($i\ge r$) and form a valid next-token predictor whose completed block K/V states never depend on noisy or future tokens. Noisy queries at position $j$ attend strictly earlier clean blocks ($b_j{>}b_r$), earlier same-block prefix tokens ($b_j{=}b_r,j{>}r$), and causal same-block noisy states ($b_j{=}b_r,j{\ge}r$), never their own block's clean latents. Whenever the noisy block holds $x_{<j}$ and \textsc{[mask]} from $j$ onward, logits at $j$ depend only on $x_{<j}$. Sequential noisy-stream decoding therefore realizes $p_\theta(x_{1:L})=\prod_{j=1}^L p_\theta(x_j\mid x_{<j})$ exactly, while the clean stream serves purely as an auxiliary training head.

\subsection{Dual-Stream Training Objective}
\label{sec:method-objective}

Each block $b$ draws $t_b\sim\mathcal{U}(0,1)$ and masks tokens independently with probability $1-s_{t_b}=t_b$ (forcing one uniform mask if none occurs). Following Block Diffusion~\citep{arriola2025bd3lm} and Diffusion Forcing~\citep{chen2024diffusionforcing}, DiffAR supervises both streams jointly. With mask indicator $\xi_j=\mathbf{1}[z_{t,j}=\textsc{[mask]}]$, masked count $N_m=\sum_{j=1}^L\xi_j$, and visible context $\mathcal{C}_j$ (Appendix Table~\ref{tab:masks}),
\begin{align}
\mathcal{L}_c &= -\frac{1}{L-1}\sum_{j=1}^{L-1}\log p_\theta(x_{j+1}\mid x_{\le j}), \nonumber\\
\mathcal{L}_n &= -\frac{1}{N_m}\sum_{j=1}^{L}\xi_j\log p_\theta(x_j\mid \mathcal{C}_j),
\label{eq:ds-streams}
\end{align}
combined with weights $w_c,w_n$ into
\begin{equation}
\mathcal{L}_{DS} = \frac{w_c\,\mathcal{L}_c + w_n\,\mathcal{L}_n}{w_c + w_n}.
\label{eq:ds-loss}
\end{equation}
Restricting $\mathcal{L}_n$ to masked slots ($\xi_j{=}1$) prevents trivial copying and matches inference inputs. Per-stream averaging keeps the $L{-}1$ clean targets from swamping masked targets; microbatch normalization, forced-mask effects, and the $w_c{:}w_n{=}2{:}1$ sweep are detailed in Appendix~\ref{app:order-avg}--\ref{app:ds-loss}.

\subsection{Inference and Refresh Stride Continuum}
\label{sec:method-inference}

Within each block, one checkpoint supports any encoder refresh stride $k\in\{1,\dots,S\}$. Each $k$-token window runs the $E$-layer encoder once on completed clean blocks and the current noisy block. That block holds emitted prefix tokens plus suffix \textsc{[mask]} slots (all \textsc{[mask]} at $k{=}S$), exchanging prefix-to-slot positional context without future-token leakage. The $D$-layer decoder then emits $k$ tokens left to right via $\mathrm{emb}(p)$. Block refresh ($k{=}S$) runs the encoder once per block ($E/S{+}D$ layer passes/token) with clean-block encoder and intra-block decoder KV caches (Appendix~\ref{app:cost}). Token refresh ($k{=}1$) re-encodes every token without an intra-block cache, while $1{<}k{<}S$ interpolates smoothly on the same weights.

Because every stride-$k$ sampler conditions position $r$ solely on $x_{<r}$, we score exact AR log-likelihood by releasing $k$ masked continuation tokens per pass left to right (\emph{coarse-to-fine stride-$k$ scoring}, CTF-$k$; Algorithm~\ref{alg:ctf}).

\section{Experiments}
\label{sec:results}

\begin{figure*}[t]
    \centering
    \includegraphics[width=1.0\textwidth]{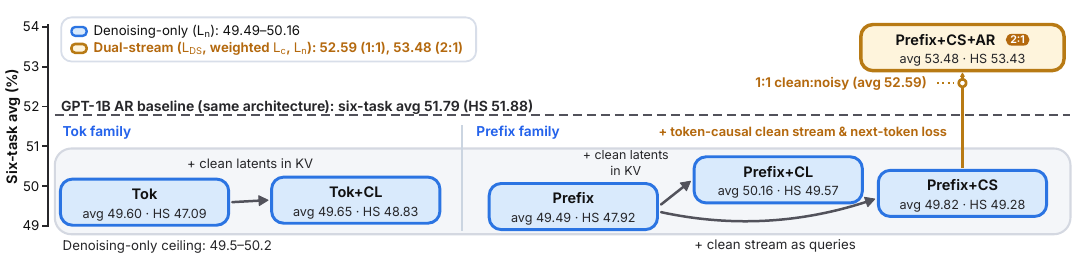}
    \caption{\textbf{Only dual-stream supervision lifts 1B downstream accuracy above GPT-1B.} Six-task 0-shot average (CTF-$k{=}1$) and HellaSwag (HS) along the 1B conditioning ablation path ($E/D{=}9/10$, $S{=}128$, 100B tokens); clean:noisy weight $w_c{:}w_n{=}2{:}1$ leads all six tasks ($53.48$ vs.\ $51.79$).}
    \label{fig:cond-path}
\end{figure*}

\subsection{Setup}
\label{sec:setup}

We ablate modeling choices at 1B, then scale to 16B against equal-token AR baselines sharing architecture, data, and training recipe (matching tokens, not FLOPs; \S\ref{sec:limitations}). At 1B, GPT-1B runs 19 dense AR layers; DiffAR splits them into encoder and causal decoder (\S\ref{sec:method-arch}), both trained on 100B FineWeb-Edu tokens~\citep{penedo2024fineweb}. At 16B, DiffAR and its baseline (AR-16B) share a DeepSeek-V2-Lite mixture-of-experts (MoE) backbone with multi-head latent attention (MLA)~\citep{deepseek2024v2} and the DeepSeek-V3 tokenizer~\citep{deepseek2024v3}. Both pretrain on 1.2T Dolma3 tokens~\citep{olmo2025olmo3} with Muon~\citep{jordan2024muon,liu2025moonlight} and midtrain on Dolmino~\citep{olmo2025olmo3,olmo2025furious} (details in Appendix~\ref{app:experimental-details}).

Our primary metric averages six 0-shot likelihood tasks: HellaSwag~\citep{zellers2019hellaswag}, PIQA~\citep{bisk2020piqa}, WinoGrande~\citep{sakaguchi2020winogrande}, ARC-Easy and ARC-Challenge~\citep{clark2018arc}, and OpenBookQA~\citep{mihaylov2018openbookqa}. Its 95\% confidence interval (CI) is $\pm 1.5$ points at both scales (Appendix~\ref{app:eval}). We also evaluate MMLU~\citep{hendrycks2021mmlu} and four generative benchmarks using exact match (EM) or pass@1: GSM8K~\citep{cobbe2021gsm8k}, Mostly Basic Python Problems (MBPP)~\citep{austin2021mbpp}, TriviaQA~\citep{joshi2017triviaqa}, and MMLU-gen. DiffAR scores likelihoods via CTF-$k$ (\S\ref{sec:method-inference}).

\subsection{Decoder Conditioning at 1B}
\label{sec:res-conditioning}

Figure~\ref{fig:cond-path} traces five additions (per-task scores in Appendix Table~\ref{tab:app-cond}): \emph{Tok} (shifted-token queries, $H_n$ KV), \emph{Prefix} ($H_n$ queries, prefix KV), \emph{+CL} (earlier clean latents), \emph{+CS} (cross-stream clean attention), and \emph{+AR} (Prefix+CS+AR; Appendix~\ref{app:ablation-conditioning}). The \emph{+AR} step pairs the token-causal clean mask with clean next-token loss $\mathcal{L}_c$. Every denoising-only variant trails GPT-1B ($49.49$--$50.16$ vs.\ $51.79$). Adding $\mathcal{L}_c$ is the only step surpassing it, reaching $52.59$ at $1{:}1$ and $53.48$ at $2{:}1$ ($+1.69$, six of six tasks positive, sign test $p{=}0.031$). Sweeping $w_c{:}w_n$ from $1{:}2$ to $2{:}1$ ($51.51\to 53.48$) holds the clean mask fixed, isolating supervision as the cause. Yet noisy-stream negative log-likelihood (NLL) sits $1.3\%$ above GPT-1B on held-out FineWeb-Edu, whereas auxiliary clean-stream NLL matches it ($+0.0005\pm 0.0023$ nats; Appendix~\ref{app:eval-nll}).

\begin{figure*}[t]
    \centering
    \includegraphics[width=1.0\textwidth]{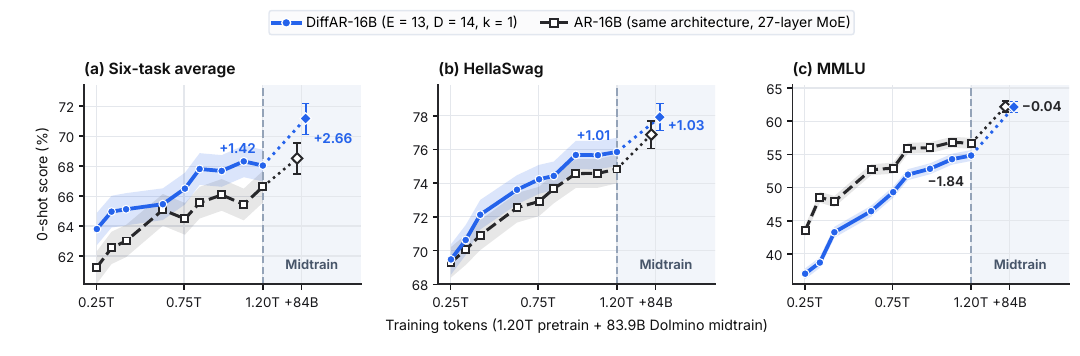}\par\vspace{-4pt}
    \caption{\textbf{DiffAR leads AR-16B across pretraining, and midtraining widens the six-task lead while closing MMLU.} Zero-shot CTF-$k{=}1$ likelihood (95\% CI bands) across 1.20T pretraining and 83.9B Dolmino tokens: (a)~six-task average ($+1.42\to+2.66$), (b)~HellaSwag, and (c)~MMLU (closing to $-0.04$).}
    \label{fig:traj}
\end{figure*}

\subsection{Depth Split, Block Size, and Loss Weight}
\label{sec:res-design}

The 1B suite fixes three choices (Appendix~\ref{app:ablation-ratio}--\ref{app:ablation-compression}, Table~\ref{tab:app-cond}). Under Prefix+CL, deepening the decoder stays within jitter of the balanced $9/10$ split, whereas thinning it to $14/5$ drops $1.44$ points. Under dual-stream training, the thin split still trails $9/10$ by $0.65$ points (Appendix Table~\ref{tab:ratio}), while Tok keeps gaining with depth, so we retain it. Clean-stream weight improves monotonically, fixing $w_c{:}w_n{=}2{:}1$ for 16B. Fixed-recipe pairs varying only block size $S$ shift token-refresh accuracy by $\le 0.39$ points. Setting $S{=}64$ at 16B halves partial-block overhead while keeping amortized encoder depth under $1.5\%$ of $D$. All main runs keep uncompressed clean latents because clean-stream Q-Former~\citep{li2023blip2} pooling raises loss ($4\times$--$32\times$) and lowers $9/10$ accuracy ($4\times$--$8\times$; Appendix Table~\ref{tab:app-compression}).

\subsection{Pretraining at 16B}
\label{sec:res-16b}

Under token refresh, DiffAR leads AR-16B on all six likelihood tasks ($68.04$ vs.\ $66.62$, $+1.42$, sign test $p{=}0.031$; Table~\ref{tab:16b-main}, Figure~\ref{fig:traj}). Reasoning tasks show the largest gains (GSM8K $+5.53$, MBPP $+4.00$), while MMLU is the sole lagging family ($-1.84$ likelihood, $-2.57$ generative). Only the GSM8K gain and MMLU deficits exclude zero under individual 95\% CIs. Auxiliary clean-stream loss stays within $1.1\%$ of AR-16B over the final hundred iterations (Appendix Table~\ref{tab:loss-parity}). Held-out noisy-stream NLL matches AR-16B on short 1{,}024-token windows ($-0.005$ nats) and trails by $0.090$ nats at full context (Appendix Table~\ref{tab:heldout-nll}). Sweeping stride on the same checkpoint lowers the six-task average monotonically from $68.04$ at $k{=}1$ down to $65.90$ under block refresh (within $\pm 1.5$; Appendix Table~\ref{tab:app-stride}).

% DiffAR paper main-text 16B tables.
% Conventions:
%  - HellaSwag/PIQA/ARC/OBQA: acc_norm; WinoGrande/MMLU: acc. Likelihood 0-shot (CTF-k1 for DiffAR).
%  - Generation: GSM8K 8-shot flexible-extract; MBPP 3-shot pass@1; TriviaQA 5-shot; MMLU-gen 5-shot.
%  - 1B decoder-conditioning breakdown lives in Appendix Table tab:app-cond (main text uses Figure fig:cond-path).
%  - 1B speed-quality continuum summary (tab:speed-main) lives in sections/results.tex (§5.7).
% ============================================================
% Table 2 (main): 16B main results, pretraining final (iter 143,052 = 1.2T tokens)
% ============================================================
\begin{table}[!b]
\centering
\caption{\textbf{At 16B and equal tokens, DiffAR leads AR-16B on all six likelihood tasks and GSM8K, and trails on MMLU.} Pretraining-final DiffAR ($13/14$, Prefix+CS+AR, $2{:}1$) vs.\ AR-16B; bold marks higher per row.}
\label{tab:16b-main}
\footnotesize
\renewcommand{\arraystretch}{0.84}
\setlength{\aboverulesep}{1.2pt}
\setlength{\belowrulesep}{1.5pt}
\setlength{\tabcolsep}{2.2pt}
\begin{tabular*}{\columnwidth}{@{\extracolsep{\fill}}lrrr@{}}
\toprule
Task (metric) & DiffAR (\%) & AR-16B (\%) & $\Delta$ \\
\midrule
\multicolumn{4}{@{}l}{\emph{Likelihood, 0-shot}} \\
HellaSwag (norm.\ acc.) & \textbf{75.85} & 74.84 & $+1.01$ \\
PIQA (norm.\ acc.)      & \textbf{81.23} & 78.89 & $+2.34$ \\
ARC-Easy (norm.\ acc.)  & \textbf{77.65} & 76.68 & $+0.97$ \\
ARC-Challenge (norm.\ acc.) & \textbf{55.38} & 53.84 & $+1.54$ \\
OpenBookQA (norm.\ acc.) & \textbf{47.40} & 46.40 & $+1.00$ \\
WinoGrande (acc)        & \textbf{70.72} & 69.06 & $+1.66$ \\
\cmidrule(lr){1-4}
Six-task average        & \textbf{68.04} & 66.62 & $+1.42$ \\
\cmidrule(lr){1-4}
MMLU (acc)              & 54.82 & \textbf{56.66} & $-1.84$ \\
\midrule
\multicolumn{4}{@{}l}{\emph{Generation}} \\
GSM8K (8-shot, EM)      & \textbf{36.77} & 31.24 & $+5.53$ \\
MBPP (3-shot, pass@1)   & \textbf{43.00} & 39.00 & $+4.00$ \\
TriviaQA (5-shot, EM)   & \textbf{62.81} & 62.54 & $+0.27$ \\
MMLU-gen (5-shot, EM)   & 57.08 & \textbf{59.65} & $-2.57$ \\
\midrule
\multicolumn{4}{@{}l}{\emph{Same DiffAR checkpoint, stride and block refresh}} \\
Six-task avg.\ ($k{=}8$, stride)  & 66.49 & \textbf{66.62} & $-0.13$ \\
Six-task avg.\ ($k{=}64$, block)  & 65.90 & \textbf{66.62} & $-0.72$ \\
\bottomrule
\end{tabular*}

\vspace{2pt}
\begin{minipage}{\linewidth}
\footnotesize
Scores (\%); DiffAR uses token refresh (CTF-$k{=}1$) unless noted; $\Delta =$ DiffAR $-$ AR.
\end{minipage}
\end{table}

\begin{figure*}[t]
    \centering
    \includegraphics[width=1.0\textwidth]{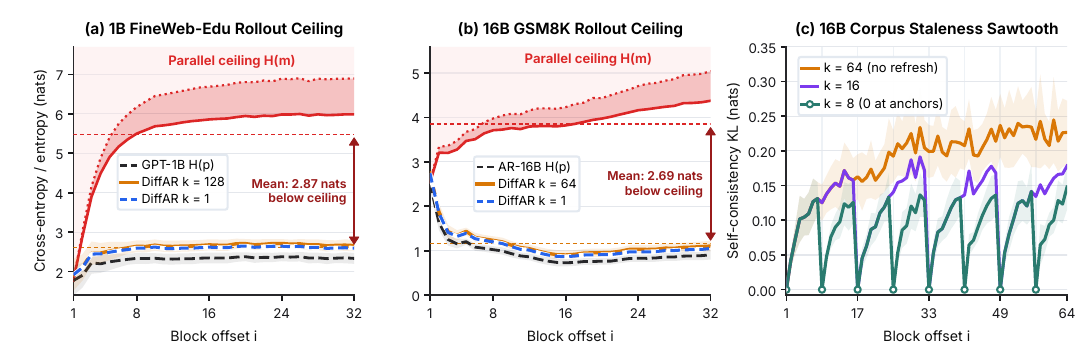}
    \caption{\textbf{Strided causal emission operates far below the one-step parallel ceiling and resets staleness every $k$ tokens.} Panels~(a)~1B FineWeb-Edu and (b)~16B GSM8K compare one-pass block refresh and token refresh against the one-step full-block parallel ceiling. (c)~16B Dolma3 self-consistency KL resets to zero at refresh anchors.}
    \label{fig:kl-decomp}
\end{figure*}

\subsection{Midtraining at 16B}
\label{sec:res-midtrain}

Dolmino midtraining widens DiffAR's token-refresh six-task lead from $+1.42$ to $+2.66$ ($71.18$ vs.\ $68.52$, outside $\pm 1.5$) and brings MMLU to parity ($-0.04$; Table~\ref{tab:16b-midtrain}, Figure~\ref{fig:traj}). GSM8K preserves its lead ($+5.08$), while MBPP ($+1.60$), TriviaQA ($-0.47$), and MMLU-gen ($-0.69$) lie within noise.

Larger strides separate short likelihood and factual recall from multi-step reasoning (Table~\ref{tab:16b-midtrain}). Block refresh ($k{=}64$) matches AR-16B on the six-task average ($68.51$ vs.\ $68.52$), trading a $4.02$-point HellaSwag drop against ARC and OpenBookQA gains, while MMLU stays at $62.14$ (Appendix~\ref{app:eval-ksweep}).

Long reasoning chains depend on fresh encoder context. Block refresh falls to $49.20$ on GSM8K and $38.60$ on MBPP. Stride refresh ($k{=}8$, $8\times$ fewer encoder passes) lifts the six-task average to $69.19$ ($+0.67$ vs.\ AR). It also recovers GSM8K to $64.29$ and MBPP to $44.20$. By contrast, MMLU-gen (eight-token cap) and nearly all TriviaQA entity answers finish inside the first refresh window. Neither $k{=}8$ nor $k{=}64$ triggers an intra-block refresh on those answers, executing identical encoder passes and matching at $63.67$ and $64.65$ (within $0.4$ points of $k{=}1$).

\begin{table}[!b]
\centering
\caption{\textbf{Midtraining widens DiffAR's six-task lead and brings MMLU and block-refresh six-task quality to parity.} Dolmino midtraining (\S\ref{sec:res-midtrain}), iter 10{,}000 (83.9B tokens); bold marks higher per row.}
\label{tab:16b-midtrain}
\footnotesize
\renewcommand{\arraystretch}{0.96}
\setlength{\aboverulesep}{1.2pt}
\setlength{\belowrulesep}{1.5pt}
\setlength{\tabcolsep}{2.2pt}
\begin{tabular*}{\columnwidth}{@{\extracolsep{\fill}}lrrr@{}}
\toprule
Task (metric) & DiffAR (\%) & AR-16B (\%) & $\Delta$ \\
\midrule
\multicolumn{4}{@{}l}{\emph{Likelihood, 0-shot}} \\
HellaSwag (norm.\ acc.) & \textbf{77.91} & 76.88 & $+1.03$ \\
PIQA (norm.\ acc.)      & \textbf{81.61} & 80.52 & $+1.09$ \\
ARC-Easy (norm.\ acc.)  & \textbf{84.93} & 83.75 & $+1.18$ \\
ARC-Challenge (norm.\ acc.) & \textbf{62.29} & 57.76 & $+4.53$ \\
OpenBookQA (norm.\ acc.) & \textbf{47.40} & 43.20 & $+4.20$ \\
WinoGrande (acc)        & \textbf{72.93} & 68.98 & $+3.95$ \\
\cmidrule(lr){1-4}
Six-task average        & \textbf{71.18} & 68.52 & $+2.66$ \\
\cmidrule(lr){1-4}
MMLU (acc)              & 62.14 & \textbf{62.18} & $-0.04$ \\
\midrule
\multicolumn{4}{@{}l}{\emph{Generation}} \\
GSM8K (8-shot, EM)      & \textbf{68.84} & 63.76 & $+5.08$ \\
MBPP (3-shot, pass@1)   & \textbf{49.40} & 47.80 & $+1.60$ \\
TriviaQA (5-shot, EM)   & 65.03 & \textbf{65.50} & $-0.47$ \\
MMLU-gen (5-shot, EM)   & 63.65 & \textbf{64.34} & $-0.69$ \\
\midrule
\multicolumn{4}{@{}l}{\emph{Same DiffAR checkpoint, block and stride refresh}} \\
Six-task avg.\ ($k{=}8$, stride)  & \textbf{69.19} & 68.52 & $+0.67$ \\
Six-task avg.\ ($k{=}64$, block)  & 68.51 & \textbf{68.52} & $-0.01$ \\
MMLU ($k{=}64$, block)            & 62.14 & \textbf{62.18} & $-0.04$ \\
GSM8K ($k{=}8$, stride)           & \textbf{64.29} & 63.76 & $+0.53$ \\
GSM8K ($k{=}64$, block)           & 49.20 & \textbf{63.76} & $-14.56$ \\
MBPP ($k{=}8$, stride)            & 44.20 & \textbf{47.80} & $-3.60$ \\
MBPP ($k{=}64$, block)            & 38.60 & \textbf{47.80} & $-9.20$ \\
TriviaQA ($k{\in}\{8,64\}$)       & 64.65 & \textbf{65.50} & $-0.85$ \\
MMLU-gen ($k{\in}\{8,64\}$)       & 63.67 & \textbf{64.34} & $-0.67$ \\
\bottomrule
\end{tabular*}

\vspace{2pt}
\begin{minipage}{\linewidth}
\footnotesize
Scores (\%); $k{=}1$ unless stated (CTF-$k$ likelihood; greedy stride-$k$; Algorithm~\ref{alg:ctf}).
\end{minipage}
\end{table}

\subsection{Parallel Marginal Ceiling and Encoder Staleness}
\label{sec:res-kl-decomp}

Controlled 32-token ancestral rollouts ($K{=}32$, two-sided Rao--Blackwell ceiling $[\hat H_{\mathrm{LB}}, \hat H_{\mathrm{UB}}]$; Figure~\ref{fig:kl-decomp}, Appendix Table~\ref{tab:app-kl-decomp}) test Proposition~\ref{prop:kl-decomp} using the one-step full-block parallel ceiling. On 1B FineWeb-Edu ($64$ prefixes, $N{=}512$ GPT-1B rollouts), reference entropy averages $2.298$ nats/token while $\hat H_{\mathrm{LB}}(m_i)$ hits $5.476$ ($\hat H_{\mathrm{UB}}{=}6.217$). One-pass block refresh ($k{=}128$) achieves $2.608$ nats, at least $2.87$ nats below that ceiling. Adding $\mathcal{L}_c$ cuts the fresh-encoder gap from Prefix+CS by $16\%$ on rollouts ($2.604\to 2.555$) and by $77\%$ in excess NLL on 1{,}920-token continuations (vs.\ $2.003$ for GPT-1B; $2.116\to 2.029$).

The same separation holds at 16B on Dolma3 ($2.576$ vs.\ $[5.063, 5.817]$) and midtrained GSM8K ($1.162$ vs.\ $[3.847, 4.258]$, $2.69$ nats below $\hat H_{\mathrm{LB}}$). On 4{,}096-token Dolma3 spans (Figure~\ref{fig:kl-decomp}(c)), self-consistency staleness $\delta_{\mathrm{stale}}(i;k)=\mathbb{E}_p[\mathrm{KL}(q^{(1)}_{\phi,i}\|q^{(k)}_{\phi,i})]$ averages $0.186$ nats under block refresh ($0.118\to 0.228$), halves below $k{=}8$, and vanishes ($\le 4.2{\times}10^{-8}$) at refresh anchors. Because $H_c$ and $\mathrm{emb}(p)$ do not depend on $k$ at a fixed prefix, stride gains flow exclusively through encoder noisy latents $H_n$.

\subsection{Inference Speed}
\label{sec:res-speed}

Block-refresh timings cache KVs on both models on the same idle GPU at batch $B$ (2{,}048 greedy tokens, 4-token prompt; Appendix~\ref{app:cost}). At $B{=}1$, 1B block refresh reaches $81.78$ vs.\ $41.51$ tok/s for GPT-1B ($1.97\times$) and matches the six-task average ($51.74$ vs.\ $51.79$, trading $-3.68$ on HellaSwag for WinoGrande and ARC-Easy gains; Table~\ref{tab:speed-main}). Incremental clean-KV caching and zero-copy scaled dot-product attention (SDPA) lift full-length speed to $2.29\times$ and hold $1.97\times$--$2.29\times$ on 256-token runs to 3{,}072 prompt tokens; an unoptimized 16B MLA prototype reaches $1.58\times$.

\begin{table}[!b]
\centering
\caption{\textbf{1B sustains $1.84\times$--$1.97\times$ block-refresh speed across batch sizes while prefix-uncached $k{=}1$ drops to $0.20\times$.} Idle-GPU greedy decoding on 1B $9/10$ ($S{=}128$, 4-token prompt, 2{,}048 tokens). At $B{=}1$, GPT-1B hits $41.51$ and DiffAR $k{=}128$ hits $81.78$ tok/s; all modes cache KVs except prefix-uncached $k{=}1$.}
\label{tab:speed-main}
\footnotesize
\renewcommand{\arraystretch}{0.98}
\setlength{\aboverulesep}{1.2pt}
\setlength{\belowrulesep}{1.5pt}
\setlength{\tabcolsep}{2.2pt}
\begin{tabular*}{\columnwidth}{@{\extracolsep{\fill}}lrrrr@{}}
\toprule
 & & \multicolumn{3}{c}{Paired speedup vs.\ GPT-1B} \\
\cmidrule(lr){3-5}
Mode ($9/10$) & Avg.\ (\%) & $B{=}1$ & $B{=}8$ & $B{=}16$ \\
\midrule
GPT-1B (AR)       & 51.79 & 1.00$\times$ & 1.00$\times$ & 1.00$\times$ \\
Block ($k{=}128$) & 51.74 & \textbf{1.97$\times$} & \textbf{1.97$\times$} & \textbf{1.84$\times$} \\
Stride ($k{=}8$)  & 52.50 & 1.71$\times^{\dagger}$ & 1.72$\times$ & 1.62$\times$ \\
Token ($k{=}1$)   & \textbf{53.48} & 1.05$\times^{\dagger}$ & 0.40$\times$ & 0.20$\times$ \\
\bottomrule
\end{tabular*}

\vspace{2pt}
\begin{minipage}{\linewidth}
\footnotesize
Avg.\ = six-task 0-shot accuracy (\%); bold = best/column. $^{\dagger}$ Four-GPU suite (GPT-1B $41.43$; $k{=}8$ $71.00$, $k{=}1$ $43.31$, $k{=}128$ $84.34$ tok/s [$2.04\times$]; Appendix Table~\ref{tab:app-stride}). VRAM: Appendix Table~\ref{tab:app-batched}.
\end{minipage}
\end{table}

Refresh stride $k$ traces a smooth frontier on one checkpoint (Table~\ref{tab:speed-main}; Appendix Figure~\ref{fig:1b-pareto}). At $k{=}8$, 1B recovers nearly half the gain ($52.50$) at $1.62\times$--$1.72\times$ across batch sizes. At $B{=}1$, eager launch overhead pushes block refresh past the $1.89\times$ depth-only ratio and uncached $k{=}1$ to $1.05\times$. Once batching saturates compute, uncached $k{=}1$ drops to $0.40\times$ ($B{=}8$) and $0.20\times$ ($B{=}16$), while cached block refresh holds $1.97\times$ and $1.84\times$ (Appendix~\ref{app:cost}). Across scales, accuracy drops monotonically with $k$ by $1.74$--$2.67$ points.

\section{Discussion}
\label{sec:discussion}

At 16B pretraining, only the GSM8K gain and the two MMLU deficits exclude zero under individual 95\% confidence intervals. Yet all six likelihood margins are positive (sign test $p{=}0.031$). Dolmino midtraining expands their mean lead to $+2.66$ points (outside $\pm 1.5$) and brings MMLU to parity (\S\ref{sec:res-16b}--\ref{sec:res-midtrain}). This sharpens the causal boundary of \S\ref{sec:analysis-rule}. Avoiding order-averaged emission and the marginal ceiling explains why DiffAR avoids diffusion degradation relative to AR. Periodic $k{=}8$ resets explain its $+15.09$-point GSM8K recovery and $+0.67$-point likelihood lead over AR-16B (\S\ref{sec:res-kl-decomp}). Outperforming AR downstream comes empirically from pairing masked encoding with $\mathcal{L}_c$ (\S\ref{sec:res-conditioning}), without a held-out NLL lead.

That downstream gains occur without a corpus NLL lead reflects horizon and regularization. All six 0-shot tasks are short ($<411$ tokens), inside the $\le 1{,}024$-token regime where 16B noisy NLL matches AR-16B ($-0.005\pm 0.006$ nats; Appendix Table~\ref{tab:heldout-nll}). At 1B, clean-stream NLL matches GPT-1B ($+0.0005\pm 0.0023$ nats), unlike the $+0.026$-nat noisy offset (Appendix~\ref{app:eval-nll}). At 4{,}096 tokens, $+0.064$ of the $+0.090$-nat NLL gap (Appendix Table~\ref{tab:heldout-nll}) already arises in the $E{+}D$ causal clean stream under dual-stream training. Cross-block noisy decoding over $D$ layers adds $+0.026$ nats. Multiple-choice QA (MCQA) and reasoning favor span planning over boilerplate, and joint $\mathcal{L}_c$ with masked infilling acts as multi-horizon regularization akin to multi-token prediction~\citep{gloeckle2024multitoken}.

MMLU is the sole pretraining family where DiffAR trails before midtraining closes the gap. Clean-stream scoring ($53.78\pm 0.42$ vs.\ $54.82$; Appendix Table~\ref{tab:app-mmlu-clean}), TriviaQA parity ($62.81$ vs.\ $62.54$), and choice-mass calibration ($83.6\%$ vs.\ $82.9\%$ on \{A--D\}) rule out scorer bugs, knowledge deficits, and answer leakage. Without prefix bypass ($\text{clean}\to\text{prefix}{=}0$), the clean stream acts as a trunk regularizer, whereas noisy queries receive same-block $\mathrm{emb}(p)$ and in-block encoder context. The nine-checkpoint trajectory reveals an $\approx 84$B-token phase-transition lag on bare 0-shot MCQA under $2{:}1$ sharing, which Dolmino QA supervision eliminates (Appendix~\ref{app:traj}).

DiffAR's speedup amortizes encoder depth over $S$ tokens with zero draft rejection, so it complements speculative decoding and batched serving. Cached block and stride refresh hold $1.84\times$ and $1.62\times$ at $B{=}16$, and a speculative drafter can still sit inside the $D$-layer decoder.

\subsection{Limitations}
\label{sec:limitations}

Comparisons match training tokens, not FLOPs. Like Block Diffusion and E2D2, dual-stream training uses ${\approx}2\times$ AR step compute, trading offline FLOPs for decode speed. Each 1B and 16B model is one run without same-scale diffusion, encoder-only, or $D$-layer AR controls. Throughput focuses on 1B dense; fused 16B MLA$+$MoE kernels and variable blocks remain open (Appendix~\ref{app:cost}). Pretraining generation uses $k{=}1$ only. Block-refresh parity trades short-choice gains for a $3.7$--$4.0$-point HellaSwag drop and $+0.258\pm 0.055$-nat 4{,}096-token NLL gap (Appendix Table~\ref{tab:heldout-nll}).

\section{Conclusion}
\label{sec:conclusion}

Masked diffusion trails autoregressive modeling because its objective averages over decoding orders and parallel emission errs by at least its conditional multi-information. DiffAR resolves both bottlenecks by pairing a bidirectional masked encoder with an exact autoregressive decoder under dual-stream training, spanning a test-time refresh frontier on one checkpoint. At 1B, block refresh matches GPT-1B at $1.84\times$--$1.97\times$ decode speed ($B{=}1$--$16$) while smaller strides outperform it. At 16B, token-refresh gains transfer across pretraining and midtraining. Midtraining brings block refresh to six-task and factual parity with AR-16B, while $k{=}8$ recovers GSM8K, narrows the MBPP gap, and leads on six-task likelihood at $8\times$ fewer encoder passes. Encoder amortization avoids draft rejection, holds under batching, and composes with decoder acceleration.

\clearpage
\section*{Impact Statement}

This work studies a modeling method for more efficient language-model inference. Its direct benefits are reduced inference cost for a given quality level, lowering the energy and serving cost of deployed models and the barrier to deploying capable models. The risks are those of language models generally (misuse, bias, hallucination) and are not created by the modeling method itself. Our efficiency claims are measured on research-scale checkpoints (1B dense and 16B MoE) with curated pretraining corpora; deployment-level energy savings depend on kernel efficiency, batching, and hardware, and we do not extrapolate them. The midtraining stage uses the public Dolmino mixture, and our license terms follow those of the constituent corpora. No new data was collected.

\bibliography{references}

@inproceedings{austin2021d3pm,
  title     = {Structured Denoising Diffusion Models in Discrete State-Spaces},
  author    = {Austin, Jacob and Johnson, Daniel D. and Ho, Jonathan and Tarlow, Daniel and van den Berg, Rianne},
  booktitle = {Advances in Neural Information Processing Systems (NeurIPS)},
  year      = {2021},
  eprint    = {2107.03006},
  archivePrefix = {arXiv},
  doi       = {10.48550/arXiv.2107.03006}
}

@inproceedings{li2022diffusionlm,
  title     = {{Diffusion-LM} Improves Controllable Text Generation},
  author    = {Li, Xiang Lisa and Thickstun, John and Gulrajani, Ishaan and Liang, Percy and Hashimoto, Tatsunori B.},
  booktitle = {Advances in Neural Information Processing Systems (NeurIPS)},
  year      = {2022},
  eprint    = {2205.14217},
  archivePrefix = {arXiv},
  doi       = {10.48550/arXiv.2205.14217}
}

@inproceedings{lou2024sedd,
  title     = {Discrete Diffusion Modeling by Estimating the Ratios of the Data Distribution},
  author    = {Lou, Aaron and Meng, Chenlin and Ermon, Stefano},
  booktitle = {International Conference on Machine Learning (ICML)},
  year      = {2024},
  eprint    = {2310.16834},
  archivePrefix = {arXiv},
  doi       = {10.48550/arXiv.2310.16834},
  note      = {Oral}
}

@inproceedings{sahoo2024mdlm,
  title     = {Simple and Effective Masked Diffusion Language Models},
  author    = {Sahoo, Subham Sekhar and Arriola, Marianne and Schiff, Yair and Gokaslan, Aaron and Marroquin, Edgar and Chiu, Justin T. and Rush, Alexander and Kuleshov, Volodymyr},
  booktitle = {Advances in Neural Information Processing Systems (NeurIPS)},
  year      = {2024},
  eprint    = {2406.07524},
  archivePrefix = {arXiv},
  doi       = {10.48550/arXiv.2406.07524}
}

@inproceedings{shi2024simplified,
  title     = {Simplified and Generalized Masked Diffusion for Discrete Data},
  author    = {Shi, Jiaxin and Han, Kehang and Wang, Zhe and Doucet, Arnaud and Titsias, Michalis K.},
  booktitle = {Advances in Neural Information Processing Systems (NeurIPS)},
  year      = {2024},
  eprint    = {2406.04329},
  archivePrefix = {arXiv},
  doi       = {10.48550/arXiv.2406.04329},
}

@inproceedings{han2023ssdlm,
  title     = {{SSD-LM}: Semi-autoregressive Simplex-based Diffusion Language Model for Text Generation and Modular Control},
  author    = {Han, Xiaochuang and Kumar, Sachin and Tsvetkov, Yulia},
  booktitle = {Proceedings of the 61st Annual Meeting of the Association for Computational Linguistics (ACL)},
  year      = {2023},
  eprint    = {2210.17432},
  archivePrefix = {arXiv},
  doi       = {10.48550/arXiv.2210.17432}
}

@inproceedings{nie2024scaling,
  title         = {Scaling up Masked Diffusion Models on Text},
  author        = {Nie, Shen and Zhu, Fengqi and Du, Chao and Pang, Tianyu and Liu, Qian and Zeng, Guangtao and Lin, Min and Li, Chongxuan},
  year          = {2025},
  eprint        = {2410.18514},
  archivePrefix = {arXiv},
  doi           = {10.48550/arXiv.2410.18514},
  booktitle     = {International Conference on Learning Representations (ICLR)}
}

@misc{ni2026flexibility,
  title         = {The Flexibility Trap: Rethinking the Value of Arbitrary Order in Diffusion Language Models},
  author        = {Ni, Zanlin and Wang, Shenzhi and Yue, Yang and Yu, Tianyu and Zhao, Weilin and Hua, Yeguo and Chen, Tianyi and Song, Jun and Yu, Cheng and Zheng, Bo and Huang, Gao},
  year          = {2026},
  eprint        = {2601.15165},
  archivePrefix = {arXiv},
  doi           = {10.48550/arXiv.2601.15165}
}

@inproceedings{arriola2025bd3lm,
  title     = {Block Diffusion: Interpolating Between Autoregressive and Diffusion Language Models},
  author    = {Arriola, Marianne and Gokaslan, Aaron and Chiu, Justin T. and Yang, Zhihan and Qi, Zhixuan and Han, Jiaqi and Sahoo, Subham Sekhar and Kuleshov, Volodymyr},
  booktitle = {International Conference on Learning Representations (ICLR)},
  year      = {2025},
  eprint    = {2503.09573},
  archivePrefix = {arXiv},
  doi       = {10.48550/arXiv.2503.09573},
  note      = {Oral}
}

@inproceedings{hoogeboom2022ardm,
  title     = {Autoregressive Diffusion Models},
  author    = {Hoogeboom, Emiel and Gritsenko, Alexey A. and Bastings, Jasmijn and Poole, Ben and van den Berg, Rianne and Salimans, Tim},
  booktitle = {International Conference on Learning Representations (ICLR)},
  year      = {2022},
  eprint    = {2110.02037},
  archivePrefix = {arXiv},
  doi       = {10.48550/arXiv.2110.02037}
}

@misc{ye2025dream,
  title         = {Dream 7{B}: Diffusion Large Language Models},
  author        = {Ye, Jiacheng and Xie, Zhihui and Zheng, Lin and Gao, Jiahui and Wu, Zirui and Jiang, Xin and Li, Zhenguo and Kong, Lingpeng},
  year          = {2025},
  eprint        = {2508.15487},
  archivePrefix = {arXiv},
  doi           = {10.48550/arXiv.2508.15487}
}

@inproceedings{nie2025llada,
  title         = {Large Language Diffusion Models},
  author        = {Nie, Shen and Zhu, Fengqi and You, Zebin and Zhang, Xiaolu and Ou, Jingyang and Hu, Jun and Zhou, Jun and Lin, Yankai and Wen, Ji-Rong and Li, Chongxuan},
  year          = {2025},
  eprint        = {2502.09992},
  archivePrefix = {arXiv},
  doi           = {10.48550/arXiv.2502.09992},
  booktitle     = {Advances in Neural Information Processing Systems (NeurIPS)}
}

@misc{gat2025setblock,
  title         = {Set Block Decoding is a Language Model Inference Accelerator},
  author        = {Gat, Itai and Ben-Hamu, Heli and Havasi, Marton and Haziza, Daniel and Reizenstein, Jeremy and Synnaeve, Gabriel and Lopez-Paz, David and Karrer, Brian and Lipman, Yaron},
  year          = {2025},
  eprint        = {2509.04185},
  archivePrefix = {arXiv},
  doi           = {10.48550/arXiv.2509.04185}
}

@misc{liu2024apar,
  title         = {{APAR}: {LLMs} Can Do Auto-Parallel Auto-Regressive Decoding},
  author        = {Liu, Mingdao and Zeng, Aohan and Wang, Bowen and Zhang, Peng and Tang, Jie and Dong, Yuxiao},
  year          = {2024},
  eprint        = {2401.06761},
  archivePrefix = {arXiv},
  doi           = {10.48550/arXiv.2401.06761}
}

@inproceedings{liu2023blockwise,
  title     = {Blockwise Parallel Transformer for Large Context Models},
  author    = {Liu, Hao and Abbeel, Pieter},
  booktitle = {Advances in Neural Information Processing Systems (NeurIPS)},
  year      = {2023},
  eprint    = {2305.19370},
  archivePrefix = {arXiv},
  doi       = {10.48550/arXiv.2305.19370}
}

@misc{draxler2026plm,
  title         = {Parallel Language Models via Variational Decoding},
  author        = {Draxler, Felix and Geyer, Robin C. and Geyfman, Daniel and Sofian, Farrin Marouf and Will, Justus and Hildebrandt, Philipp and Migliorini, Giosue and Srivastava, Prakhar and Peddiraju, Gagan Sai Trinadh Duggaraju and Pandey, Kushagra and Gon{\c{c}}alves, Jorge da Silva and Tavares, Elijah and Groeneveld, Jan Niklas and Meng, Yang and Vogt, Julia E. and Mandt, Stephan},
  year          = {2026},
  eprint        = {2610.26693},
  archivePrefix = {arXiv},
  doi           = {10.48550/arXiv.2610.26693}
}

@article{raffel2020t5,
  title   = {Exploring the Limits of Transfer Learning with a Unified Text-to-Text Transformer},
  author  = {Raffel, Colin and Shazeer, Noam and Roberts, Adam and Lee, Katherine and Narang, Sharan and Matena, Michael and Zhou, Yanqi and Li, Wei and Liu, Peter J.},
  journal = {Journal of Machine Learning Research},
  volume  = {21},
  number  = {140},
  pages   = {1--67},
  year    = {2020},
  eprint  = {1910.10683},
  archivePrefix = {arXiv}
}

@inproceedings{arriola2025e2d2,
  title     = {Encoder-Decoder Diffusion Language Models for Efficient Training and Inference},
  author    = {Arriola, Marianne and Schiff, Yair and Phung, Hao and Gokaslan, Aaron and Kuleshov, Volodymyr},
  booktitle = {Advances in Neural Information Processing Systems (NeurIPS)},
  year      = {2025},
  eprint    = {2510.22852},
  archivePrefix = {arXiv},
  doi       = {10.48550/arXiv.2510.22852}
}

@inproceedings{leviathan2023fast,
  title     = {Fast Inference from Transformers via Speculative Decoding},
  author    = {Leviathan, Yaniv and Kalman, Matan and Matias, Yossi},
  booktitle = {International Conference on Machine Learning (ICML)},
  year      = {2023},
  eprint    = {2211.17192},
  archivePrefix = {arXiv},
  doi       = {10.48550/arXiv.2211.17192},
  note      = {Oral}
}

@inproceedings{gloeckle2024multitoken,
  title     = {Better \& Faster Large Language Models via Multi-token Prediction},
  author    = {Gloeckle, Fabian and Youbi Idrissi, Badr and Rozi{\`e}re, Baptiste and Lopez-Paz, David and Synnaeve, Gabriel},
  booktitle = {International Conference on Machine Learning (ICML)},
  year      = {2024},
  eprint    = {2404.19737},
  archivePrefix = {arXiv},
  doi       = {10.48550/arXiv.2404.19737}
}

@misc{deepseek2024v2,
  title         = {{DeepSeek-V2}: A Strong, Economical, and Efficient Mixture-of-Experts Language Model},
  author        = {{DeepSeek-AI} and Liu, Aixin and Feng, Bei and others},
  year          = {2024},
  eprint        = {2405.04434},
  archivePrefix = {arXiv},
  doi           = {10.48550/arXiv.2405.04434}
}

@misc{deepseek2024v3,
  title         = {{DeepSeek-V3} Technical Report},
  author        = {{DeepSeek-AI} and Liu, Aixin and Feng, Bei and others},
  year          = {2024},
  eprint        = {2412.19437},
  archivePrefix = {arXiv},
  doi           = {10.48550/arXiv.2412.19437}
}

@misc{jordan2024muon,
  title         = {Muon: An optimizer for hidden-layer neural networks},
  author        = {Jordan, Keller and Jin, Yuchen and Boza, Vlado and You, Jiacheng and Cesista, Franz and Newhouse, Laker and Bernstein, Jeremy},
  year          = {2024},
  howpublished  = {GitHub repository \url{https://github.com/KellerJordan/Muon}},
}

@misc{liu2025moonlight,
  title         = {Muon is Scalable for {LLM} Training},
  author        = {Liu, Jingyuan and Su, Jianlin and Yao, Xingcheng and Jiang, Zhejun and Lai, Guokun and Du, Yulun and Qin, Yidao and Xu, Weixin and Lu, Enzhe and Yan, Junjie and Chen, Yanru and Zheng, Huabin and Liu, Yibo and Liu, Shaowei and Yin, Bohong and He, Weiran and Zhu, Han and Wang, Yuzhi and Wang, Jianzhou and Dong, Mengnan and Zhang, Zheng and Kang, Yongsheng and Zhang, Hao and Xu, Xinran and Zhang, Yutao and Wu, Yuxin and Zhou, Xinyu and Yang, Zhilin},
  year          = {2025},
  eprint        = {2502.16982},
  archivePrefix = {arXiv},
  doi           = {10.48550/arXiv.2502.16982},
}

@inproceedings{penedo2024fineweb,
  title         = {The {FineWeb} Datasets: Decanting the Web for the Finest Text Data at Scale},
  author        = {Penedo, Guilherme and Kydl{\'i}{\v{c}}ek, Hynek and {Ben Allal}, Loubna and Lozhkov, Anton and Mitchell, Margaret and Raffel, Colin and Von Werra, Leandro and Wolf, Thomas},
  year          = {2024},
  eprint        = {2406.17557},
  archivePrefix = {arXiv},
  doi           = {10.48550/arXiv.2406.17557},
  booktitle     = {Advances in Neural Information Processing Systems (NeurIPS) Datasets and Benchmarks Track}
}

@inproceedings{olmo2025furious,
  title     = {2 {OLMo} 2 Furious},
  author    = {{OLMo Team} and Walsh, Pete and Soldaini, Luca and Groeneveld, Dirk and Lo, Kyle and Arora, Shane and Bhagia, Akshita and Gu, Yuling and Huang, Shengyi and Jordan, Matt and Lambert, Nathan and Schwenk, Dustin and Tafjord, Oyvind and others},
  booktitle = {Conference on Language Modeling (COLM)},
  year      = {2025},
  eprint    = {2501.00656},
  archivePrefix = {arXiv},
  doi       = {10.48550/arXiv.2501.00656}
}

@misc{olmo2025olmo3,
  title         = {{OLMo} 3},
  author        = {{OLMo Team} and Ettinger, Allyson and Bertsch, Amanda and Kuehl, Bailey and Graham, David and Heineman, David and Groeneveld, Dirk and Brahman, Faeze and Timbers, Finbarr and Ivison, Hamish and Morrison, Jacob and Poznanski, Jake and Lo, Kyle and Soldaini, Luca and others},
  year          = {2025},
  eprint        = {2512.13961},
  archivePrefix = {arXiv},
  doi           = {10.48550/arXiv.2512.13961}
}

@misc{dong2024flexattention,
  title         = {{FlexAttention}: A Programming Model for Generating Optimized Attention Kernels},
  author        = {Dong, Juechu and Feng, Boyuan and Guessous, Driss and Liang, Yanbo and He, Horace},
  year          = {2024},
  eprint        = {2412.05496},
  archivePrefix = {arXiv},
  doi           = {10.48550/arXiv.2412.05496}
}

@inproceedings{cheng2025sdar,
  title         = {{SDAR}: A Synergistic Diffusion-AutoRegression Paradigm for Scalable Sequence Generation},
  author        = {Cheng, Shuang and Bian, Yihan and Liu, Dawei and Zhang, Linfeng and Yao, Qian and Tian, Zhongbo and Wang, Wenhai and Guo, Qipeng and Chen, Kai and Qi, Biqing and Zhou, Bowen},
  year          = {2026},
  eprint        = {2510.06303},
  archivePrefix = {arXiv},
  doi           = {10.48550/arXiv.2510.06303},
  booktitle     = {Findings of the Association for Computational Linguistics: ACL}
}

@inproceedings{wu2025fastdllm,
  title         = {{Fast-dLLM}: Training-Free Acceleration of Diffusion {LLM} by Enabling {KV} Cache and Parallel Decoding},
  author        = {Wu, Chengyue and Zhang, Hao and Xue, Shuchen and Liu, Zhijian and Diao, Shizhe and Zhu, Ligeng and Luo, Ping and Han, Song and Xie, Enze},
  year          = {2026},
  eprint        = {2505.22618},
  archivePrefix = {arXiv},
  doi           = {10.48550/arXiv.2505.22618},
  booktitle     = {International Conference on Learning Representations (ICLR)}
}

@misc{wu2025fastdllmv2,
  title         = {{Fast-dLLM} v2: Efficient Block-Diffusion {LLM}},
  author        = {Wu, Chengyue and Zhang, Hao and Xue, Shuchen and Diao, Shizhe and Fu, Yonggan and Liu, Zhijian and Molchanov, Pavlo and Luo, Ping and Han, Song and Xie, Enze},
  year          = {2025},
  eprint        = {2509.26328},
  archivePrefix = {arXiv},
  doi           = {10.48550/arXiv.2509.26328}
}

@inproceedings{chen2024diffusionforcing,
  title     = {Diffusion Forcing: Next-token Prediction Meets Full-Sequence Diffusion},
  author    = {Chen, Boyuan and Marti Monso, Diego and Du, Yilun and Simchowitz, Max and Tedrake, Russ and Sitzmann, Vincent},
  booktitle = {Advances in Neural Information Processing Systems (NeurIPS)},
  year      = {2024},
  eprint    = {2407.01392},
  archivePrefix = {arXiv},
  doi       = {10.48550/arXiv.2407.01392}
}

@inproceedings{wang2025fasterthanar,
  title         = {Diffusion {LLMs} Can Do Faster-Than-{AR} Inference via Discrete Diffusion Forcing},
  author        = {Wang, Xu and Xu, Chenkai and Jin, Yijie and Jin, Jiachun and Zhang, Hao and Deng, Zhijie},
  year          = {2026},
  eprint        = {2508.09192},
  archivePrefix = {arXiv},
  doi           = {10.48550/arXiv.2508.09192},
  booktitle     = {International Conference on Learning Representations (ICLR)}
}

@inproceedings{li2025refusion,
  title         = {{ReFusion}: A Diffusion Large Language Model with Parallel Autoregressive Decoding},
  author        = {Li, Jia-Nan and Guan, Jian and Wu, Wei and Li, Chongxuan},
  year          = {2026},
  eprint        = {2512.13586},
  archivePrefix = {arXiv},
  doi           = {10.48550/arXiv.2512.13586},
  booktitle     = {International Conference on Learning Representations (ICLR)}
}

@misc{song2025seeddiffusion,
  title         = {Seed Diffusion: A Large-Scale Diffusion Language Model with High-Speed Inference},
  author        = {Song, Yuxuan and Zhang, Zheng and Luo, Cheng and Gao, Pengyang and Xia, Fan and Luo, Hao and Li, Zheng and Yang, Yuehang and Yu, Hongli and Qu, Xingwei and Fu, Yuwei and Su, Jing and Zhang, Ge and Huang, Wenhao and Wang, Mingxuan and Yan, Lin and Jia, Xiaoying and Liu, Jingjing and Ma, Wei-Ying and Zhang, Ya-Qin and Wu, Yonghui and Zhou, Hao},
  year          = {2025},
  eprint        = {2508.02193},
  archivePrefix = {arXiv},
  doi           = {10.48550/arXiv.2508.02193}
}

@inproceedings{zhou2024transfusion,
  title         = {Transfusion: Predict the Next Token and Diffuse Images with One Multi-Modal Model},
  author        = {Zhou, Chunting and Yu, Lili and Babu, Arun and Tirumala, Kushal and Yasunaga, Michihiro and Shamis, Leonid and Kahn, Jacob and Ma, Xuezhe and Zettlemoyer, Luke and Levy, Omer},
  year          = {2025},
  eprint        = {2408.11039},
  archivePrefix = {arXiv},
  doi           = {10.48550/arXiv.2408.11039},
  booktitle     = {International Conference on Learning Representations (ICLR)}
}

@inproceedings{li2024mar,
  title     = {Autoregressive Image Generation without Vector Quantization},
  author    = {Li, Tianhong and Tian, Yonglong and Li, He and Deng, Mingyang and He, Kaiming},
  booktitle = {Advances in Neural Information Processing Systems (NeurIPS)},
  year      = {2024},
  eprint    = {2406.11838},
  archivePrefix = {arXiv},
  doi       = {10.48550/arXiv.2406.11838},
}

@inproceedings{ou2024your,
  title         = {Your Absorbing Discrete Diffusion Secretly Models the Conditional Distributions of Clean Data},
  author        = {Ou, Jingyang and Nie, Shen and Xue, Kaiwen and Zhu, Fengqi and Sun, Jiacheng and Li, Zhenguo and Li, Chongxuan},
  year          = {2025},
  eprint        = {2406.03736},
  archivePrefix = {arXiv},
  booktitle     = {International Conference on Learning Representations (ICLR)}
}

@inproceedings{zheng2024masked,
  title         = {Masked Diffusion Models are Secretly Time-Agnostic Masked Models and Exploit Inaccurate Categorical Sampling},
  author        = {Zheng, Kaiwen and Chen, Yongxin and Mao, Hanzi and Liu, Ming-Yu and Zhu, Jun and Zhang, Qinsheng},
  year          = {2025},
  eprint        = {2409.02908},
  archivePrefix = {arXiv},
  booktitle     = {International Conference on Learning Representations (ICLR)}
}

@inproceedings{xue2025any,
  title         = {Any-Order {GPT} as Masked Diffusion Model: Decoupling Formulation and Architecture},
  author        = {Xue, Shuchen and Xie, Tianyu and Hu, Tianyang and Feng, Zijin and Sun, Jiacheng and Kawaguchi, Kenji and Li, Zhenguo and Ma, Zhi-Ming},
  year          = {2026},
  eprint        = {2506.19935},
  archivePrefix = {arXiv},
  booktitle     = {International Conference on Machine Learning (ICML)}
}

@inproceedings{sahoo2025esoteric,
  title         = {Esoteric Language Models: A Family of Any-Order Diffusion {LLMs}},
  author        = {Sahoo, Subham Sekhar and Yang, Zhihan and Akhauri, Yash and Liu, Johnna and Singh, Deepansha and Cheng, Zhoujun and Liu, Zhengzhong and Xing, Eric and Thickstun, John and Vahdat, Arash},
  year          = {2026},
  eprint        = {2506.01928},
  archivePrefix = {arXiv},
  booktitle     = {International Conference on Machine Learning (ICML)}
}

@inproceedings{uria2013deep,
  title         = {A Deep and Tractable Density Estimator},
  author        = {Uria, Benigno and Murray, Iain and Larochelle, Hugo},
  year          = {2014},
  eprint        = {1310.1757},
  archivePrefix = {arXiv},
  booktitle     = {International Conference on Machine Learning (ICML)}
}

@inproceedings{shih2022training,
  title         = {Training and Inference on Any-Order Autoregressive Models the Right Way},
  author        = {Shih, Andy and Sadigh, Dorsa and Ermon, Stefano},
  year          = {2022},
  eprint        = {2205.13554},
  archivePrefix = {arXiv},
  booktitle     = {Advances in Neural Information Processing Systems (NeurIPS)}
}

@misc{pynadath2026why,
  title         = {Why Any-Order Autoregressive Models Need Two-Stream Attention: A Structural-Semantic Tradeoff},
  author        = {Pynadath, Patrick and Zhang, Ruqi},
  year          = {2026},
  eprint        = {2602.16092},
  archivePrefix = {arXiv},
  doi           = {10.48550/arXiv.2602.16092}
}

@article{watanabe1960information,
  title   = {Information Theoretical Analysis of Multivariate Correlation},
  author  = {Watanabe, Satosi},
  journal = {IBM Journal of Research and Development},
  volume  = {4},
  number  = {1},
  pages   = {66--82},
  year    = {1960}
}

@inproceedings{kim2025train,
  title         = {Train for the Worst, Plan for the Best: Understanding Token Ordering in Masked Diffusions},
  author        = {Kim, Jaeyeon and Shah, Kulin and Kontonis, Vasilis and Kakade, Sham and Chen, Sitan},
  year          = {2025},
  eprint        = {2502.06768},
  archivePrefix = {arXiv},
  booktitle     = {International Conference on Machine Learning (ICML)}
}

@inproceedings{gong2024scalingdiffugpt,
  author = {Gong, Shansan and Agarwal, Shivam and Zhang, Yizhe and Ye, Jiacheng and Zheng, Lin and Li, Mukai and An, Chenxin and Zhao, Peilin and Bi, Wei and Han, Jiawei and Peng, Hao and Kong, Lingpeng},
  title = {Scaling Diffusion Language Models via Adaptation from Autoregressive Models},
  booktitle = {International Conference on Learning Representations (ICLR)},
  year = {2025},
  eprint = {2410.17891},
  archivePrefix = {arXiv},
  doi = {10.48550/arXiv.2410.17891}
}

@inproceedings{ho2024blocktransformer,
  title         = {Block Transformer: Global-to-Local Language Modeling for Fast Inference},
  author        = {Ho, Namgyu and Bae, Sangmin and Kim, Taehyeon and Jo, Hyunjik and Kim, Yireun and Schuster, Tal and Fisch, Adam and Thorne, James and Yun, Se-Young},
  booktitle     = {Advances in Neural Information Processing Systems (NeurIPS)},
  year          = {2024},
  eprint        = {2406.02657},
  archivePrefix = {arXiv},
  doi           = {10.48550/arXiv.2406.02657}
}

@inproceedings{yu2023megabyte,
  title         = {{MEGABYTE}: Predicting Million-byte Sequences with Multiscale Transformers},
  author        = {Yu, Lili and Simig, D{\'a}niel and Flaherty, Colin and Aghajanyan, Armen and Zettlemoyer, Luke and Lewis, Mike},
  booktitle     = {Advances in Neural Information Processing Systems (NeurIPS)},
  volume        = {36},
  year          = {2023},
  eprint        = {2305.07185},
  archivePrefix = {arXiv},
  doi           = {10.48550/arXiv.2305.07185}
}

@inproceedings{li2023blip2,
  title     = {{BLIP}-2: Bootstrapping Language-Image Pre-training with Frozen Image Encoders and Large Language Models},
  author    = {Li, Junnan and Li, Dongxu and Savarese, Silvio and Hoi, Steven},
  booktitle = {International Conference on Machine Learning (ICML)},
  pages     = {19730--19742},
  year      = {2023},
  eprint    = {2301.12597},
  archivePrefix = {arXiv},
  doi       = {10.48550/arXiv.2301.12597}
}

@inproceedings{zellers2019hellaswag,
  title     = {{HellaSwag}: Can a Machine Really Finish Your Sentence?},
  author    = {Zellers, Rowan and Holtzman, Ari and Bisk, Yonatan and Farhadi, Ali and Choi, Yejin},
  booktitle = {Proceedings of the 57th Annual Meeting of the Association for Computational Linguistics (ACL)},
  pages     = {4791--4800},
  year      = {2019},
  doi       = {10.18653/v1/P19-1472}
}

@inproceedings{bisk2020piqa,
  title     = {{PIQA}: Reasoning about Physical Commonsense in Natural Language},
  author    = {Bisk, Yonatan and Zellers, Rowan and Le Bras, Ronan and Gao, Jianfeng and Choi, Yejin},
  booktitle = {Proceedings of the AAAI Conference on Artificial Intelligence (AAAI)},
  volume    = {34},
  pages     = {7432--7439},
  year      = {2020},
  doi       = {10.1609/aaai.v34i05.6239}
}

@inproceedings{sakaguchi2020winogrande,
  title     = {{WinoGrande}: An Adversarial {Winograd} Schema Challenge at Scale},
  author    = {Sakaguchi, Keisuke and Le Bras, Ronan and Bhagavatula, Chandra and Choi, Yejin},
  booktitle = {Proceedings of the AAAI Conference on Artificial Intelligence (AAAI)},
  volume    = {34},
  pages     = {8732--8740},
  year      = {2020}
}

@misc{clark2018arc,
  title         = {Think You Have Solved Question Answering? {Try} {ARC}, the {AI2} Reasoning Challenge},
  author        = {Clark, Peter and Cowhey, Isaac and Etzioni, Oren and Khot, Tushar and Sabharwal, Ashish and Schoenick, Carissa and Tafjord, Oyvind},
  year          = {2018},
  eprint        = {1803.05457},
  archivePrefix = {arXiv}
}

@inproceedings{mihaylov2018openbookqa,
  title     = {Can a Suit of Armor Conduct Electricity? {A} New Dataset for Open Book Question Answering},
  author    = {Mihaylov, Todor and Clark, Peter and Khot, Tushar and Sabharwal, Ashish},
  booktitle = {Proceedings of the Conference on Empirical Methods in Natural Language Processing (EMNLP)},
  pages     = {2381--2391},
  year      = {2018},
  doi       = {10.18653/v1/D18-1260}
}

@inproceedings{hendrycks2021mmlu,
  title         = {Measuring Massive Multitask Language Understanding},
  author        = {Hendrycks, Dan and Burns, Collin and Basart, Steven and Zou, Andy and Mazeika, Mantas and Song, Dawn and Steinhardt, Jacob},
  booktitle     = {International Conference on Learning Representations (ICLR)},
  year          = {2021},
  eprint        = {2009.03300},
  archivePrefix = {arXiv}
}

@misc{cobbe2021gsm8k,
  title         = {Training Verifiers to Solve Math Word Problems},
  author        = {Cobbe, Karl and Kosaraju, Vineet and Bavarian, Mohammad and Chen, Mark and Jun, Heewoo and Kaiser, Lukasz and Plappert, Matthias and Tworek, Jerry and Hilton, Jacob and Nakano, Reiichiro and Hesse, Christopher and Schulman, John},
  year          = {2021},
  eprint        = {2110.14168},
  archivePrefix = {arXiv}
}

@misc{austin2021mbpp,
  title         = {Program Synthesis with Large Language Models},
  author        = {Austin, Jacob and Odena, Augustus and Nye, Maxwell and Bosma, Maarten and Michalewski, Henryk and Dohan, David and Jiang, Ellen and Cai, Carrie and Terry, Michael and Le, Quoc and Sutton, Charles},
  year          = {2021},
  eprint        = {2108.07732},
  archivePrefix = {arXiv}
}

@inproceedings{joshi2017triviaqa,
  title     = {{TriviaQA}: A Large Scale Distantly Supervised Challenge Dataset for Reading Comprehension},
  author    = {Joshi, Mandar and Choi, Eunsol and Weld, Daniel and Zettlemoyer, Luke},
  booktitle = {Proceedings of the 55th Annual Meeting of the Association for Computational Linguistics (ACL)},
  pages     = {1601--1611},
  year      = {2017},
  doi       = {10.18653/v1/P17-1147}
}
\bibliographystyle{icml2027}

\clearpage
\appendix
\setcounter{dbltopnumber}{2}
\setcounter{topnumber}{2}
\setcounter{totalnumber}{3}
\makeatletter\setlength{\@fptop}{0pt}\setlength{\@dblfptop}{0pt}\setlength{\@fpsep}{14pt}\setlength{\@dblfpsep}{14pt}\makeatother
\sloppy
\setlength{\emergencystretch}{2.5em}
% =====================================================================
% Appendix for "DiffAR: Intra-Block Autoregressive Decoding for Efficient
% Diffusion Language Models".
%
% This file is \input{} by main.tex immediately after \appendix, so it
% must NOT contain \appendix itself. Structure:
%   A. Experimental Details   (config table, data, evaluation, inference cost incl. throughput tables)
%   B. Masked Diffusion as an Order Average   (derivation, kept in full)
%   C. Dual-Stream Loss Details               (definitions, kept in full)
%   D. Attention Masks                        (per-layer recurrence, compression, backend parity)
%   E. Additional Results                     (1B ablations, 16B extras)
%   F. Reproducibility Statement, G. Author Contributions (if shown)
% No code-level details (file names, flags, line numbers): the code is released.
% =====================================================================

\section{Experimental Details}
\label{app:experimental-details}

\subsection{Training Configurations}
\label{app:config}

Table~\ref{tab:app-config} lists the configurations behind every number in the paper. The ablation suite of Appendix~\ref{app:ablations} varies the depth split, conditioning, block size, and attention backend around DiffAR-1B, and each table states its own setting. Both AR baseline learning rates ($3{\times}10^{-4}$ at 1B, $7{\times}10^{-4}$ at 16B) were transferred unchanged to DiffAR without per-method tuning.

\begin{table*}[t]
\centering
\caption{\textbf{DiffAR and its AR baseline share the architecture and training recipe at each scale.} DiffAR-1B is the main 1B setup ($E{=}9$, $D{=}10$, Prefix+CS+AR at $2{:}1$). Rows that differ specify the modeling method; dash marks not applicable, ``same'' matches DiffAR at that scale, MLA is multi-head latent attention, and MoE is mixture of experts.}
\label{tab:app-config}
\small
\renewcommand{\arraystretch}{0.88}
\setlength{\tabcolsep}{2.2pt}
\begin{tabular*}{\textwidth}{@{\extracolsep{\fill}}lcccc@{}}
\toprule
 & DiffAR-1B & GPT-1B & DiffAR-16B & AR-16B \\
\midrule
Layers ($E$/$D$) & 19 (9/10) & 19 & 27 (13/14) & 27 \\
Hidden size & 2{,}048 & same & 2{,}048 & same \\
Heads & 16 & same & 16 (MLA, KV-LoRA rank 512) & same \\
FFN / MoE & dense, 5{,}504 & same & 64 experts, top-6, $+$ shared expert & same \\
Parameters (total / active) & 1.03B / -- & same & 15.82B / 2.24B & same \\
Tokenizer & LLaMA & same & DeepSeek-V3 & same \\
Vocabulary & 32{,}001 incl.\ \textsc{[mask]} (padded 32{,}064) & same & 128{,}896 (padded) & same \\
Embeddings & tied & same & untied & same \\
Block size $S$ & 128 & -- & 64 & -- \\
Sequence length & 2{,}048 & same & 4{,}096 & same \\
Pretraining data / tokens & FineWeb-Edu / 100B & same & Dolma3 / 1.2T & same \\
Midtraining data / tokens & -- & -- & Dolmino / 83.9B (of 92.08B) & same \\
Midtraining iterations & -- & -- & 10{,}000 (10{,}972/epoch; 11{,}921 cosine horizon) & same \\
Midtraining warmup & -- & -- & 1{,}193 & same \\
Global batch & 1{,}024 & same & 2{,}048 & same \\
Optimizer & AdamW & same & Muon & same \\
Learning rate (cosine) & $3{\times}10^{-4}\to3{\times}10^{-5}$ & same & $7{\times}10^{-4}\to7{\times}10^{-5}$ & same \\
Midtraining learning rate & -- & -- & $1{\times}10^{-4}\to 1{\times}10^{-5}$ (cosine) & same \\
Warmup / total iterations & 477 / 47{,}684 & same & 2{,}000 / 143{,}052 & same \\
Weight decay / precision & 0.1 / bf16 & same & 0.1 / bf16 & same \\
Conditioning & Prefix+CS+AR & -- & same & -- \\
Loss weight $w_c{:}w_n$ & $2{:}1$ & -- & same & -- \\
Corruption & random mask & -- & same & -- \\
Attention backend & FlexAttention & -- & same & -- \\
\bottomrule
\end{tabular*}
\end{table*}

\subsection{Data}
\label{app:data}

Each DiffAR model and its baseline train on the same corpus, and the two midtraining runs see identical tokens in the same order. The 1B pair trains on FineWeb-Edu~\citep{penedo2024fineweb} (100B tokens). The 16B pair pretrains on Dolma3~\citep{olmo2025olmo3} (1.2T tokens) and then midtrains for one pass over the Dolmino mixture from OLMo~3~\citep{olmo2025olmo3,olmo2025furious}. That mixture combines instruction data, code, mathematics, science, synthetic QA, and web text. The converted Dolmino corpus measures 92.08B tokens; one epoch is 10{,}972 iterations at the pretraining batch size and sequence length, and we report the final regular 1{,}000-step checkpoint at iteration 10{,}000 (83.9B tokens).

\subsection{Evaluation}
\label{app:eval}

\phantomsection
\paragraph{Likelihood scoring.}
\label{app:eval-ctf}
DiffAR has no single teacher-forced pass over a continuation: the continuation must be corrupted, and its likelihood depends on how corruption is released. All quality numbers use coarse-to-fine (CTF) scoring with release step $k{=}1$ (Algorithm~\ref{alg:ctf}), except stride-$k{>}1$ rows (Tables~\ref{tab:16b-main}, \ref{tab:16b-midtrain}, \ref{tab:speed-main}, \ref{tab:app-stride}, \ref{tab:speed}, and~\ref{tab:heldout-nll}) and clean-stream teacher-forcing rows (Tables~\ref{tab:app-mmlu-clean} and~\ref{tab:heldout-nll}). The continuation starts fully masked. Each round runs one encoder--decoder pass, adds ground-truth log-probabilities at the released positions, and writes those tokens into the noisy stream. For $k{=}1$, that is one pass per scored token. When position $r$ is scored with $k{=}1$, every continuation position before $r$ holds its ground truth and every position from $r$ onward remains masked. Table~\ref{tab:masks} (\S\ref{sec:method-masks}) forbids a noisy query from attending its own block's clean latent and makes the clean stream token-causal. No future token therefore reaches logits at $r$, even though the encoder sees the clean continuation. With token refresh, CTF-$k{=}1$ is the exact autoregressive log-likelihood $\sum_r\log p_\theta(x_r\mid x_{<r})$. For block refresh (Table~\ref{tab:speed}), one encoder pass per block precedes a single causal decoder pass over all $S$ positions. That pass reproduces sequential block-refresh logits and gives the exact autoregressive log-likelihood of the block-refresh model.

\begin{table}[b]
\centering
\caption{\textbf{Scoring MMLU through the clean stream does not close the gap to AR-16B.} Pretraining-final DiffAR-16B, MMLU 0-shot accuracy ($\pm$1 standard error, SE) over 14{,}042 questions: CTF-$k{=}1$ through the noisy stream, teacher forcing through the clean stream, and AR-16B; bold marks best. Because $\text{clean}\to\text{prefix}{=}0$ omits direct prefix bypass, the clean stream acts as an auxiliary trunk regularizer while noisy queries receive same-block $\mathrm{emb}(p)$ bypass and in-block encoder context, explaining $53.78<54.82$.}
\label{tab:app-mmlu-clean}
\small
\setlength{\tabcolsep}{2.2pt}
\begin{tabular*}{\columnwidth}{@{\extracolsep{\fill}}lr@{}}
\toprule
Model and scoring path & MMLU (\%) \\
\midrule
DiffAR-16B, CTF-$k{=}1$, noisy stream & 54.82 $\pm$ 0.42 \\
DiffAR-16B, teacher forcing, clean stream & 53.78 $\pm$ 0.42 \\
AR-16B baseline, teacher forcing & \textbf{56.66} $\pm$ 0.42 \\
\bottomrule
\end{tabular*}
\end{table}

\phantomsection
\paragraph{Release step.}
\label{app:eval-ksweep}
Token refresh and block refresh are the ends of a continuum. For any $1<k<S$, CTF-$k$ scores the exact autoregressive likelihood of a \emph{stride-$k$} model. The encoder refreshes once every $k$ emitted tokens, with the noisy stream holding tokens emitted before the current window. The decoder emits left to right, conditioning on all earlier in-block tokens through the prefix stream (Table~\ref{tab:masks}), regardless of $k$. Each round of Algorithm~\ref{alg:ctf} therefore scores the $k$ positions of one window with one encoder pass, with windows anchored at the first unreleased position of each block. The same model generates with a sampler that refreshes the encoder on the same stride-$k$ schedule.

Table~\ref{tab:app-stride} sweeps the stride on both scales. The six-task average falls monotonically as stride grows. Meanwhile, 1B greedy throughput rises from $43.31$ tok/s ($k{=}1$) to $84.34$ tok/s ($k{=}128$), saturating above $k{=}32$ ($82.70$--$84.34$ tok/s, within $2\%$). All 1B throughputs in Table~\ref{tab:app-stride} use one four-GPU counter-balanced idle suite with zero co-tenants (same-session GPT-1B mean $41.43$ tok/s, range $40.67$--$42.21$). Its $k{=}128$ mean ($84.34$ tok/s, $2.04\times$ paired) agrees within $3.1\%$ of Table~\ref{tab:speed} ($81.78$ tok/s, $1.97\times$). Under block refresh ($k{=}128$), DiffAR-1B scores HellaSwag $48.20$, PIQA $69.86$, ARC-Easy $63.89$, ARC-Challenge $34.64$, OpenBookQA $38.60$, and WinoGrande $55.25$ (mean $51.74$ vs.\ GPT-1B $51.79$; Table~\ref{tab:app-cond} gives GPT-1B per-task scores). Because 0-shot MMLU scores single-token choices, Algorithm~\ref{alg:ctf} runs the same single pass for every stride $k\ge 1$. Pretraining 16B scores $54.83$ under block refresh vs.\ $54.82$ under token refresh (one bf16 tie flip). After midtraining, block refresh (CTF-$k{=}64$) scores HellaSwag $72.86$, PIQA $78.73$, ARC-Easy $84.43$, ARC-Challenge $60.92$, OpenBookQA $45.60$, and WinoGrande $68.51$. That yields a six-task average of $68.51$ vs.\ AR-16B $68.52$ ($-0.01\pm 1.5$) alongside an identical $62.14$ on MMLU ($-0.04\pm 1.1$).

\begin{table}[b]
\centering
\caption{\textbf{Quality falls monotonically with encoder refresh stride $k$ while speed rises and saturates.} Six-task average under CTF-$k$ at the final pretraining checkpoint: (a)~1B ($S{=}128$) with paired idle-GPU throughput (2{,}048 greedy tokens, 4-token prompt) and (b)~16B ($S{=}64$). Here $^{\ast}$ marks block refresh ($k{=}S$).}
\label{tab:app-stride}
\footnotesize
\renewcommand{\arraystretch}{0.92}
\setlength{\tabcolsep}{2.2pt}

\noindent\textbf{(a) 1B stride sweep ($S{=}128$)}\\[2pt]
\begin{tabular*}{\columnwidth}{@{\extracolsep{\fill}}rrrr@{}}
\toprule
Stride $k$ & Passes/block & 1B avg.\ (\%) & 1B tok/s \\
\midrule
1   & 128        & \textbf{53.48} & 43.31 \\
8   & 16         & 52.50          & 71.00 \\
32  & 4          & 52.06          & 82.70 \\
128 & 1$^{\ast}$ & 51.74$^{\ast}$ & \textbf{84.34}$^{\ast}$ \\
\bottomrule
\end{tabular*}

\vspace{5pt}
\noindent\textbf{(b) 16B stride sweep ($S{=}64$)}\\[2pt]
\begin{tabular*}{\columnwidth}{@{\extracolsep{\fill}}rrr@{}}
\toprule
Stride $k$ & Passes/block & 16B avg.\ (\%) \\
\midrule
1  & 64         & \textbf{68.04} \\
4  & 16         & 67.18 \\
8  & 8          & 66.49 \\
16 & 4          & 66.05 \\
64 & 1$^{\ast}$ & 65.90$^{\ast}$ \\
\bottomrule
\end{tabular*}

\vspace{2pt}
\begin{minipage}{\linewidth}
\footnotesize
Bold = best per column. All 1B tok/s entries are means over four counter-balanced idle-GPU greedy sessions (same-session GPT-1B: $41.43$ tok/s; uncached at $k{=}1$); speed-only 1B strides $k\in\{2, 4, 64\}$ reach $45.78$, $60.45$, and $83.86$ tok/s.
\end{minipage}
\end{table}

\begin{algorithm}[t]
\caption{\textbf{CTF-$k$ scoring releases $k$ positions of the first block with unreleased tokens per round.}}
\label{alg:ctf}
\begin{algorithmic}[1]
\REQUIRE prompt $x_{1:L_p}$, continuation $x_{L_p+1:L_p+m}$, block size $S$, release step $k$
\STATE $L_{\mathrm{pad}} \leftarrow \lceil (L_p+m)/S \rceil S$; \; $z \leftarrow [\,x_{1:L_p}\mid \textsc{[mask]}\times (L_{\mathrm{pad}}-L_p)\,]$
       \COMMENT{continuation and tail padded with masks}
\STATE $R \leftarrow \{L_p+1,\dots,L_p+m\}$; \; $\mathrm{ll} \leftarrow 0$
\WHILE{$R \neq \emptyset$}
  \STATE $b \leftarrow \lfloor (\min(R)-1)/S\rfloor$ \COMMENT{first block with unreleased tokens}
  \STATE $U \leftarrow$ first $\min(k,\,|R\cap\text{block }b|)$ positions of $R\cap\text{block }b$
  \STATE run one forward pass with clean stream $x$ (padded to $L_{\mathrm{pad}}$) and noisy stream $z$; the decoder's
         prefix stream carries $x_{<r}$ within block $b$ exactly as at training time
  \STATE $\mathrm{ll} \leftarrow \mathrm{ll} + \sum_{r\in U}\log p_\theta(x_r\mid x_{<r},z)$
  \STATE $z_r \leftarrow x_r$ for all $r\in U$; \; $R \leftarrow R\setminus U$
\ENDWHILE
\STATE \textbf{return} $\mathrm{ll}$
\end{algorithmic}
\end{algorithm}

\paragraph{Metrics.}
For multiple-choice tasks, each choice continuation is scored with CTF-$k{=}1$ (or CTF-$k$ for stride and block-refresh rows). The model picks the highest-scoring choice. HellaSwag, PIQA, ARC-Easy, ARC-Challenge, and OpenBookQA use length-normalized accuracy, while WinoGrande and MMLU use raw accuracy. DiffAR scores with the noisy stream of the Prefix+CS+AR decoder and the AR baseline with a standard teacher-forced pass; 16B evaluation uses block size 64, sequence length 4{,}096, and the FlexAttention backend. Re-evaluation jitter is the change when scoring the same checkpoint twice on the same hardware. One such pair differed by 0.4 points, so we ignore differences below ${\sim}0.5$ points.

\paragraph{Confidence intervals.}
Each single-task accuracy carries an analytic binomial 95\% interval of $1.96\sqrt{p(1-p)/n}$. That gives $\pm$0.8--2.9 points on five of the six 16B tasks ($\pm$4.4 for OpenBookQA, $n{=}500$; $\pm$0.8 per model and $\pm$1.1 between models for MMLU, $n{\approx}$14k). A between-model margin carries roughly $\sqrt{2}$ times that width. The GSM8K half-width is $\pm$3.6 at $n{=}1{,}319$ (unpaired binomial variance conservatively upper-bounds paired error). Treating the six margins as independent gives a standard error equal to one sixth of the root sum of their variances. That yields $\pm$1.5 at 1B ($\pm$1.53 exact) and at both 16B stages. A margin excludes zero under its 95\% confidence interval when its magnitude exceeds the half-width; the sign test is two-sided over the six likelihood tasks.

\paragraph{Generation.}
Generation results (Tables~\ref{tab:16b-main} and~\ref{tab:16b-midtrain}) use greedy decoding (temperature $0$) and standard lm-evaluation-harness task settings with identical prompts, stop strings, and metrics for both models. GSM8K uses 8-shot flexible-extraction EM on the final answer (256-token cap, stopping at the next question or EOS). Stride-$k{=}8$ and block-$k{=}64$ GSM8K rows in Table~\ref{tab:16b-midtrain} share the identical prompt, stop strings, and greedy stride-$k$ schedule (\S\ref{sec:method-inference}). MBPP is 3-shot pass@1 (256 new tokens, stopping at the end-of-code marker). TriviaQA is 5-shot EM after whitespace normalization (32 new tokens, stopping at a newline, period, or comma). MMLU-gen is 5-shot EM on the extracted response (8 new tokens, stopping at end-of-sequence or a newline). Because MMLU-gen caps at 8 tokens and nearly all TriviaQA answers finish inside the first 8-token window, $k{=}8$ and $k{=}64$ trigger no intra-block refresh, running identical encoder passes and producing identical scores ($63.67$ and $64.65$).

\phantomsection
\paragraph{Held-out NLL.}
\label{app:eval-nll}
For held-out NLL (\S\ref{sec:res-conditioning}), we take the first 64 FineWeb-Edu validation documents. The first 128-token block stays visible, and CTF-$k{=}1$ scores the remaining 1{,}920 tokens ($122{,}880$ total) through the noisy stream; AR uses one teacher-forced pass. Paired by document, the noisy stream sits $0.026\pm0.004$ nats above AR ($2.0293$ vs.\ $2.0031$; higher on 55 of 64 documents). DiffAR's clean stream matches AR ($2.0036$ vs.\ $2.0031$; $+0.0005\pm0.0023$). The sampled stream's NLL is thus $1.3\%$ above the AR baseline's at 1B, matching the sign of the 16B gap of $5.0\%$ on 4{,}096-token windows (Table~\ref{tab:heldout-nll}).

\subsection{Inference Cost}
\label{app:cost}

\paragraph{KV caches.}
Generation uses two KV caches. A block-local decoder cache builds static context K/Vs once per block and appends decoder K/Vs per token. An encoder clean-stream cache reuses completed clean-block K/Vs, and compressed runs add an incremental Q-Former cache. The cached path yields the same greedy output up to argmax flips at bf16 near-ties. Token-refresh decoding cannot use the intra-block decoder cache because current-block encoder states change every token; our $k{=}1$ benchmark path also omits the completed-block clean cache (unlike cached $k{=}8$). Under stride-$k$ inference, each refresh boundary $a_k(i)=\lfloor(i{-}1)/k\rfloor k$ re-prefills the decoder's intra-block noisy KV states over $1{:}a_k(i)$ from the refreshed encoder output $H_n^{(0)}$ before emitting the next $k$ tokens.

\paragraph{Depth-only estimate.}
Under block refresh, a generated token requires one forward pass through the $D$ decoder layers, while the encoder runs once per block of $S$ tokens, i.e.\ $E/S$ encoder layers per token. Counting layer passes only, assume equal latency for one-token decoder and fused-block encoder layers, ignoring attention cost. The speedup over a pure AR model traversing all $E{+}D$ layers is
\begin{equation}
    \text{speedup} \;\approx\; \frac{E+D}{D + E/S}
    \;\xrightarrow[S \to \infty]{}\; \frac{E+D}{D}.
    \label{eq:speedup}
\end{equation}
At $S{=}128$ the ratio is $1.35\times$, $1.89\times$, and $3.72\times$ at $5/14$, $9/10$, and $14/5$, and its $S\to\infty$ limit $(E{+}D)/D$ is $1.36\times$, $1.90\times$, and $3.80\times$; at the 16B split $13/14$ the limit is $1.93\times$. The limit is a depth-only reference, not a bound on measured throughput, which the $9/10$ dual-stream and $14/5$ Prefix rows exceed (\emph{Layer-count reference}). More generally, $E/k{+}D$ counts serial layer passes per token (weight reads in the memory-bandwidth-bound regime). Because each encoder pass processes an $S$-token block, token-layer encoder FLOPs grow with $S/k$. Under token refresh ($k{=}1$), batched execution quickly becomes compute-bound, matching the $0.20\times$ throughput at $B{=}16$ in Table~\ref{tab:speed-main}.

\begin{table*}[t]
\centering
\caption{\textbf{Throughput follows the depth split; the 9/10 dual-stream model decodes $1.97\times$ faster than GPT-1B.} Single-GPU greedy decoding (batch 1, 4-token prompt, 2{,}048 tokens, KV cache on both sides) by split $E/D$ and conditioning. Here Prefix$+$c4/c8 denotes Q-Former clean-stream compression, depth-only is $(E{+}D)/(D{+}E/S)$ at $S{=}128$, and Avg.\ reports block (blk) and token (tok) refresh.}
\label{tab:speed}\label{tab:app-speed}
\small
\setlength{\tabcolsep}{2.2pt}
\begin{tabular*}{\textwidth}{@{\extracolsep{\fill}}llrrrrr@{}}
\toprule
Model ($E/D$) & Cond. & tok/s & Speedup & Depth-only & Avg.\ (blk, \%) & Avg.\ (tok, \%) \\
\midrule
GPT-1B (19-layer AR) & --   & 41.51  & 1.00$\times$ & -- & \textbf{51.79} & 51.79 \\
DiffAR 5/14  & Prefix+CL      & 56.11  & 1.35$\times$ & 1.35$\times$ & -- & 50.35 \\
DiffAR 9/10  & Prefix+CL      & 76.53  & 1.84$\times$ & 1.89$\times$ & -- & 50.16 \\
DiffAR 9/10  & Prefix+CS+AR & 81.78 & 1.97$\times$ & 1.89$\times$ & 51.74 & \textbf{53.48} \\
DiffAR 9/10  & Prefix+c8    & 87.93  & 2.12$\times$ & -- & -- & 48.72 \\
DiffAR 14/5  & Prefix+CL      & 144.09 & 3.47$\times$ & 3.72$\times$ & -- & 48.72 \\
DiffAR 14/5  & Prefix+CS+AR & 152.70 & 3.68$\times$ & 3.72$\times$ & 48.43 & 51.94 \\
DiffAR 14/5  & Prefix       & \textbf{165.88} & \textbf{4.00$\times$} & 3.72$\times$ & -- & 48.25 \\
DiffAR 14/5  & Prefix+c4    & 163.29 & 3.93$\times$ & -- & 45.43 & 47.83 \\
\bottomrule
\end{tabular*}

\vspace{2pt}
\begin{minipage}{\linewidth}
\footnotesize
Depth-only = layer-count estimate of Eq.~\eqref{eq:speedup}. Each DiffAR row was timed back to back with GPT-1B on the same GPU in each of eight sessions (one per GPU, GPT-1B before and after the rows); tok/s are means over sessions, and Speedup is the mean of the per-session ratios. Prefix+CS+AR rows use clean:noisy weights $2{:}1$ ($9/10$) and $1{:}1$ ($14/5$); blk = CTF-$k{=}128$, one encoder refresh per block, the decoding mode of the throughput column and the block-refresh model's exact AR likelihood (Appendix~\ref{app:eval-ctf}). Bold = best in column. ``--'' = not applicable (Conditioning for GPT-1B; Depth-only for GPT-1B and compressed Prefix$+$c4/c8) or not evaluated (quality).
\end{minipage}
\end{table*}

\begin{figure*}[t]
    \centering
    \includegraphics[width=\textwidth]{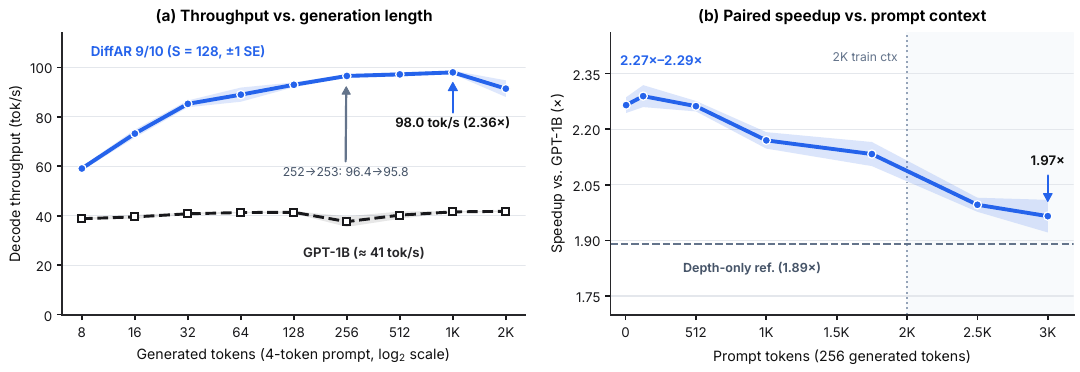}
    \caption{\textbf{Block-refresh throughput amortizes across generation length and holds across multi-kilotoken prompt contexts.} Greedy single-GPU decoding vs.\ GPT-1B ($9/10$, $S{=}128$, four idle L20X GPUs, $\pm 1$~SE). Panel~(a) sweeps generation length from a 4-token prompt; panel~(b) sweeps prompt length for 256 generated tokens with the $1.89\times$ depth-only line and 2{,}048-token limit.}
    \label{fig:1b-length}
\end{figure*}

\paragraph{Measurement conditions.}
Table~\ref{tab:app-speed} times eight exclusive idle sessions on one GPU type (L20X) under \S\ref{sec:res-speed}'s greedy protocol. Each session brackets the eight DiffAR rows between two GPT-1B runs and computes each row's speedup against its own session's GPT-1B baseline. Each row's paired speedup ranged over $4$--$6.5\%$ of its mean across sessions, and the three repeats within a process spread by a median of $3\%$. After removing per-token KV copies and quadratic clean-KV re-projection and adding lossless early exit, we re-ran the 256-token context sweep. Four counter-balanced exclusive idle L20X GPUs ran these checks (zero co-tenants; Figure~\ref{fig:1b-length}). Across prompt lengths $L_p\in\{4,128,512,1{,}024,1{,}792\}$ within the 2{,}048-token context, DiffAR $9/10$ reaches $2.27\times$, $2.29\times$, $2.26\times$, $2.17\times$, and $2.13\times$ (94.0--85.8 vs.\ 40.2--42.0 tok/s). In extrapolated 4{,}096-context runs, it holds $2.00\times$ ($L_p{=}2{,}560$; 83.3 vs.\ 41.7) and $1.97\times$ ($L_p{=}3{,}072$; 80.0 vs.\ 40.7 tok/s). Lossless decoder early exit collapses the old $252\to 253$ partial-block cliff from $-31\%$ (86.0$\to$59.4 tok/s) to $0.7\%$ (96.44$\to$95.80 tok/s), leaving only one extra encoder block pass. Separately, shrinking the encoder tail $S_{\mathrm{enc}}\in\{16,32,64\}$ on 128-token prompts leaves 16-token latency near early-stop 128 (287--307 vs.\ 287~ms, $7.77\times$ faster than 2{,}230~ms whole-block, $\mathrm{KL}{=}0.0$; 563--571 vs.\ 563~ms at 32 tokens, $3.95\times$). On a fixed-$S$ checkpoint this shifts teacher-forced NLL by $+0.001$--$0.006$~nats; variable power-of-two training block sizes would avoid that shift. The stride sweep (Table~\ref{tab:app-stride}) and the $k{\in}\{1,8\}$ rows of Table~\ref{tab:speed-main} ($43.31$ and $71.00$ tok/s; $1.05\times$ and $1.71\times$ vs.\ GPT-1B at $41.43$ tok/s) come from the earlier four-GPU idle suite. In that suite, $k{=}1$ is prefix-uncached and block refresh ($k{=}128$) reaches $84.34$ tok/s ($2.04\times$). On the 16B MLA$+$MoE pretraining pair, an unoptimized PyTorch SDPA block-refresh prototype reaches $1.58\times$ paired greedy speedup ($18.67$ vs.\ $11.78$~tok/s across four idle L20X GPUs, 2{,}048 tokens from a 4-token prompt). Fused MLA and MoE inference kernels are left to future work.

\paragraph{Incremental clean-KV cache and zero-copy SDPA buffers.}
In the earlier eight-session Table~\ref{tab:app-speed} benchmark, Prefix+CL rows re-projected historical clean-latent K/V per block and copied attention slices per token. That placed Prefix+CL below single-stream Prefix ($3.47\times$ vs.\ $4.00\times$ at $14/5$, and $1.84\times$ at $9/10$). We added incremental cross-block clean-KV projection and contiguous SDPA buffers across four exclusive idle GPUs (2{,}048 tokens, 4-token prompt, GPT-1B at $41.71$ tok/s). That lifts $9/10$ Prefix+CL to $96.11$ tok/s ($2.30\times$), $14/5$ Prefix+CL to $175.78$ tok/s ($4.21\times$), and $9/10$ Prefix+CS+AR to $95.46$ tok/s ($2.29\times$). The earlier deficit was therefore purely an implementation artifact.

\paragraph{Layer-count reference and batched decoding.}
Equation~\eqref{eq:speedup} is a reference, not an upper bound. In Table~\ref{tab:app-speed}, $5/14$ Prefix+CL matches its depth-only ratio, while $9/10$ Prefix+CL, $14/5$ Prefix+CL, and $14/5$ dual-stream fall $1$--$7\%$ below theirs. Meanwhile, $9/10$ dual-stream and $14/5$ Prefix exceed theirs ($1.97\times$ vs.\ $1.89\times$ and $4.00\times$ vs.\ $3.72\times$). Both also exceed the $S\to\infty$ limit ($1.90\times$ and $3.80\times$), showing that an AR layer and a decoder layer do not have identical per-layer wall-clock cost in eager execution. At batch size 1 in eager PyTorch, Python and CUDA launch overhead dominates arithmetic cost. Small dispatch differences between the decoder step and full-stack AR loop therefore shift ratios by several percent and keep uncached token refresh near cached AR. Table~\ref{tab:app-batched} removes that launch-bound regime by running counter-balanced batched greedy generation ($B\in\{8,16\}$, 2{,}048 tokens from a 4-token prompt) on exclusive idle L20X GPUs (zero co-tenants before and after every subprocess). Once batching saturates compute and memory bandwidth, uncached token refresh ($k{=}1$) drops to $0.40\times$ ($B{=}8$) and $0.20\times$ ($B{=}16$). Cached block refresh ($k{=}128$) holds $1.97\times$ ($B{=}8$) and $1.84\times$ ($B{=}16$, just below the $1.89\times$ depth-only ratio), while stride $k{=}8$ holds $1.72\times$ and $1.62\times$. Across all DiffAR modes, every batch row produces identical greedy tokens across all 2{,}048 steps. On 128-token probes against $B{=}1$, block refresh matches exactly, whereas $k{=}8$ and $k{=}1$ show bf16 tie flips starting at tokens 19 and 44. We also probed graph compilation on the fused Transformer Engine path (256 tokens, $B\in\{1,8\}$). Default compilation slows GPT-1B ($0.79\times$, $0.82\times$) and DiffAR block refresh ($0.79\times$, $0.78\times$) due to graph breaks and dynamic cache lengths, and CUDA-graph capture fails on both.

\begin{figure}[t]
    \centering
    \includegraphics[width=\columnwidth]{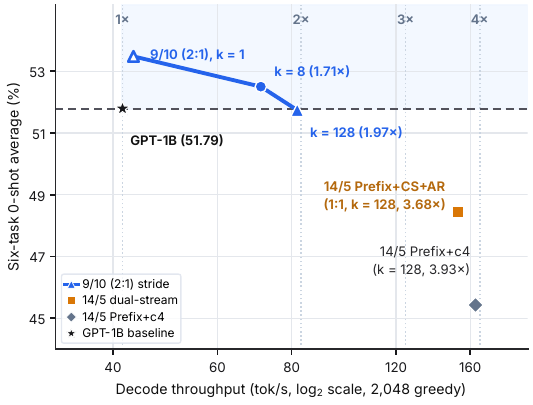}
    \caption{\textbf{One 1B checkpoint traces a matched-mode quality--speed frontier across refresh strides.} Six-task CTF-$k$ average vs.\ 2{,}048-token greedy throughput on idle L20X GPUs (Table~\ref{tab:speed-main}; Table~\ref{tab:app-speed}). Prefix$+$c4 denotes $4\times$ Q-Former clean-stream compression ($14/5$, $3.93\times$); for $9/10$, $k{\in}\{1,8\}$ come from the four-GPU stride suite while $k{=}128$ uses the eight-session mean ($^{\dagger}$ in Table~\ref{tab:speed-main}).}
    \label{fig:1b-pareto}
\end{figure}

\begin{table*}[t]
\centering
\caption{\textbf{Batched greedy decoding drops uncached token refresh to $0.20\times$ while cached block refresh holds $1.84\times$ to $1.97\times$.} Counter-balanced idle-GPU greedy generation (1B dense $9/10$, $S{=}128$, 4-token prompt, 2{,}048 tokens per sequence; KV cache on both sides, uncached at $k{=}1$). Speedup divides by same-GPU GPT-1B aggregate throughput.}
\label{tab:app-batched}
\footnotesize
\renewcommand{\arraystretch}{0.92}
\setlength{\tabcolsep}{2.2pt}
\begin{tabular*}{\textwidth}{@{\extracolsep{\fill}}llrrrr@{}}
\toprule
Batch $B$ & Model / refresh mode & Agg.\ tok/s & Per-seq tok/s & Speedup & Peak VRAM (MiB) \\
\midrule
8  & GPT-1B (19-layer AR, cached)       & 323.41 & 40.43 & 1.00$\times$ & 4{,}527.0 \\
8  & DiffAR, block ($k{=}128$, cached)  & \textbf{638.16} & \textbf{79.77} & \textbf{1.97$\times$} & 4{,}921.4 \\
8  & DiffAR, stride ($k{=}8$, cached)   & 556.43 & 69.55 & 1.72$\times$ & 4{,}925.2 \\
8  & DiffAR, token ($k{=}1$, uncached)  & 129.13 & 16.14 & 0.40$\times$ & 4{,}204.1 \\
\midrule
16 & GPT-1B (19-layer AR, cached)       & 655.49 & 40.97 & 1.00$\times$ & 7{,}028.7 \\
16 & DiffAR, block ($k{=}128$, cached)  & \textbf{1{,}203.88} & \textbf{75.24} & \textbf{1.84$\times$} & 7{,}810.3 \\
16 & DiffAR, stride ($k{=}8$, cached)   & 1{,}058.62 & 66.16 & 1.62$\times$ & 7{,}817.9 \\
16 & DiffAR, token ($k{=}1$, uncached)  & 134.33 & 8.40  & 0.20$\times$ & 6{,}348.4 \\
\bottomrule
\end{tabular*}

\vspace{2pt}
\begin{minipage}{\linewidth}
\footnotesize
Each batch size ran on an exclusive idle L20X GPU (zero co-tenants before and after every subprocess) using counter-balanced forward and reverse passes bracketing GPT-1B. Bold marks the best throughput and speedup within each batch size.
\end{minipage}
\end{table*}

\paragraph{Throughput versus generation length and prompt context.}
With incremental clean-KV caching, zero-copy SDPA buffers, and lossless decoder early exit, the main $9/10$ checkpoint ($S{=}128$) already reaches $59.1$ tok/s ($1.52\times$) at 8 generated tokens. It crosses $2.0\times$ by 32 tokens ($85.3$ tok/s), peaks at $98.0$ tok/s ($2.36\times$) at 1{,}024 tokens, and holds $91.4$ tok/s ($2.19\times$) at 2{,}048 across four idle GPUs (Figure~\ref{fig:1b-length}(a)). This tail reflects bimodal per-GPU variance relative to the $95.46$ tok/s ($2.29\times$) standalone 2{,}048-token benchmark above. Across prompt lengths of 4--3{,}072 tokens, speedups stay at $1.97\times$--$2.29\times$ (Figure~\ref{fig:1b-length}(b)).

\section{Masked Diffusion as an Order Average}
\label{app:order-avg}

Equation~\eqref{eq:order-avg} is the known equivalence between the masked-diffusion objective and the any-order autoregressive objective \citep{hoogeboom2022ardm,ou2024your,shi2024simplified,zheng2024masked}. We recall the coefficient-matching argument for independent per-token masking and the log-linear schedule so that the deviations of our implemented objective, listed at the end of this appendix, can be stated precisely. Let $L$ be the sequence length and $t\sim\mathcal{U}(0,1)$ the diffusion time. Under the log-linear schedule $s_t=1-t$ of \S\ref{sec:method-objective}, the masking probability $1-s_t=t$ is itself uniform, and each position is independently replaced by \textsc{[mask]} with probability $t$. Writing $M_t$ for the masked set and $\bar M_t$ for its complement, the simplified objective is
\begin{multline}
    \mathcal{L}_{\mathrm{MDLM}}(\theta)
    = \mathbb{E}_{t}\,\mathbb{E}_{x,c}\,\mathbb{E}_{M_t}
      \Big[\frac{1}{tL}\sum_{i\in M_t} \\
      -\log p_\theta\big(x_i \mid x_{\bar M_t}, c\big)\Big],
    \label{eq:app-obj}
\end{multline}
where $1/t$ is the log-linear schedule weight and $1/L$ is the per-position normalization we use for reporting; the constant does not affect the identity. Fix a pair $(i,U)$ consisting of a target position $i$ and a visible context $U\subseteq[L]\setminus\{i\}$ of size $u=|U|$. The pair contributes $-\log p_\theta(x_i\mid x_U,c)$ exactly for the mask patterns whose visible set is $U$ and which mask $i$, i.e.\ with probability $t^{L-u}(1-t)^u$. Its coefficient in Equation~\eqref{eq:app-obj} is therefore
\begin{equation}
    \begin{aligned}
    \frac{1}{L}\int_0^1 \frac{1}{t}\, t^{L-u}(1-t)^u \, dt
    &= \frac{1}{L}\int_0^1 t^{L-u-1}(1-t)^u \, dt \\
    &= \frac{1}{L}\,\frac{(L-u-1)!\,u!}{L!}.
    \end{aligned}
\end{equation}
On the order side, a uniformly random order $\sigma$ realizes the pair $(i,U)$ at step $j=u+1$ when the first $u$ elements of $\sigma$ are exactly the elements of $U$ and $\sigma(u{+}1)=i$. There are $u!\,(L-u-1)!$ such orders, each with probability $1/L!$, and each contributes $-\log p_\theta(x_i\mid x_U,c)$ with the outer factor $1/L$ of Equation~\eqref{eq:order-avg}. The coefficient is thus $u!\,(L-u-1)!/(L\cdot L!)$, identical to the masked side, and summing over all pairs proves the identity.

\paragraph{Time independence and schedule invariance.}
The identity assumes a time-agnostic mask-conditioned predictor, matching our noisy stream from encoder latent to decoder output. This is a premise of Eq.~\eqref{eq:order-avg}, not an extra result. For a $t$-conditioned denoiser under $t\sim\mathcal{U}(0,1)$, the posterior given visible set $U$ is $p(t\mid U)\propto t^{L-u}(1-t)^u$, i.e.\ $\mathrm{Beta}(L-u+1,\,u+1)$. Multiplying by the $1/t$ weight turns each term into $\mathbb{E}_{t\sim\mathrm{Beta}(L-u,\,u+1)}[\ell_\theta(i,U;t)]$ while leaving the per-pair coefficient $u!\,(L-u-1)!/(L\cdot L!)$ unchanged. The identity is also invariant to the noise schedule: with the simplified-NELBO weight $-s'_t/(1-s_t)$ in place of $1/t$, substituting $v=1-s_t$ (so $dv=-s'_t\,dt$) gives the per-pair coefficient $\int_0^1 v^{L-u-1}(1-v)^u\,dv=(L-u-1)!\,u!/L!$, independent of the schedule. The per-step weights therefore remain uniform for any differentiable strictly monotone survival schedule with $s_0{=}1$, $s_1{=}0$.

\paragraph{Deviations of the implemented objective.}
The identity is derived at the sequence level; the implemented masked-stream objective differs from it in three ways, plus one $O(1/S)$ correction. (i)~Training is blockwise: each block draws its own time $t_b$ and averages over block-respecting orders within the block, not over all $L!$ global orders. The ground-truth prefix stays visible through the encoder's clean stream, so the conditioning differs from the all-orders average of bare visible-set conditionals. (ii)~The masked-token-mean normalization $1/\sum_{j=1}^{L} \xi_j$ (Eq.~\eqref{eq:ds-streams}) replaces the per-block schedule weight $1/(t_b S)$. For a single block ($N_B{=}1$) under our log-linear schedule $s_t{=}1{-}t$, normalizing by the realized mask count $|M_b|{=}S{-}u$ yields per-pair coefficient $\frac{1}{S-u}\int_0^1 t^{S-u}(1-t)^u\,dt = (S-u-1)!\,u!/(S{+}1)!$, matching Equation~\eqref{eq:app-obj} up to the constant factor $S/(S{+}1)$. When $N_B{=}L/S>1$, our implementation divides by the total mask count across the entire microbatch ($N_{\mathrm{blk}}{=}B_{\mathrm{micro}}\cdot L/S \gg 1$ blocks; $256$ at 1B, $128$ at 16B). By the law of large numbers, the denominator concentrates tightly around its expectation $N_{\mathrm{blk}} S / 2$, so each masked slot carries nearly constant weight. Marginalizing over $t_b\sim\mathcal{U}(0,1)$ yields an effective step weight proportional to $\frac{2(S-u)}{S+1}$. That tilts roughly $S\times$ toward high-mask states ($u{=}0$ over $u{=}S{-}1$) compared with uniform $1/(t_b S)$ weighting. (iii)~The identity describes the encoder's noisy stream. The decoder's noisy terms additionally see the true $x_{<j}$ of their own block through the token prefix. Thus the term at a masked position $j$ conditions on $x_{<j}$ and on unmasked same-block positions $r>j$. The corresponding orders visit positions $1,\dots,j-1$ first and then $j$, with the unmasked positions after $j$ visible as side information; the fully masked block of inference is the case without side information. Finally, forced masking (a uniformly chosen position is masked when none is) doubles the probability of every single-mask pattern, from $1/(S(S{+}1))$ to $2/(S(S{+}1))$, an $O(1/S)$ correction to the totals.

\subsection{Proof of Proposition 1 and Marginal-Ceiling Sandwich Estimators}
\label{app:prop1-proof}

\paragraph{Part 1 (Parallel marginal ceiling).}
In Eq.~\eqref{eq:multi-info}, the conditional multi-information is $I(x_M\mid x_U) = \sum_{i\in M} H(x_i\mid x_U) - H(x_M\mid x_U) \ge 0$. For a length-$S$ block given context $c$, assume block-aligned prompt length $L_p \bmod S = 0$ (general prompts shift block index by $L_p \bmod S$). Fix reference $p(x_{1:S}\mid c)=\prod_{i=1}^S p_i(x_i\mid x_{<i},c)$ with slot marginals $m_i(v\mid c)=\mathbb{E}_{p(X_{<i}\mid c)}[p_i(v\mid X_{<i},c)]$ (abbreviated $m_i(v)$ and $X_i\mid X_{<i}$ in Proposition~\ref{prop:kl-decomp}). Expanding the log-ratio of any factorized predictor $q^{\mathrm{par}}_\theta(x_{1:S}\mid c)=\prod_{i=1}^S q_{\theta,i}(x_i\mid c)$ gives
\begin{align*}
&\mathrm{KL}\!\left(p(X_{1:S}\mid c)\,\Big\|\,{\textstyle\prod_{i=1}^S} q_{\theta,i}(X_i\mid c)\right) \\
&\;= {\textstyle\sum_{i=1}^S} \mathbb{E}_{p}\!\left[\log\frac{p_i(X_i\mid X_{<i},c)}{m_i(X_i\mid c)} + \log\frac{m_i(X_i\mid c)}{q_{\theta,i}(X_i\mid c)}\right] \\
&\;= {\textstyle\sum_{i=1}^S} I(X_i;\, X_{<i}\mid c) \\
&\;\quad + {\textstyle\sum_{i=1}^S} \mathrm{KL}\big(m_i(\cdot\mid c)\,\|\,q_{\theta,i}(\cdot\mid c)\big),
\end{align*}
where the second equality applies the tower property $\mathbb{E}_{p(X_{1:i}\mid c)}[f(X_i)]=\mathbb{E}_{m_i}[f(X_i)]$. Adding $H(X_i\mid X_{<i},c)$ to the $i$-th summand gives the offsetwise decomposition in Eq.~\eqref{eq:strided-decomp}, $\mathbb{E}_p[-\log q_{\theta,i}] = H(X_i\mid X_{<i}) + I(X_i;X_{<i}) + \mathrm{KL}(m_i\|q_{\theta,i}) \ge H(m_i)$ (with $c$ implicit, since $H(X_i\mid X_{<i},c) + I(X_i;X_{<i}\mid c) = H(m_i(\cdot\mid c))$). For a $P$-token parallel step over unrevealed set $M$ given revealed tokens $U$, replacing $(S,c)$ by $(P,(c,x_U))$ gives the identical lower bound $\sum_{i\in M} H(X_i\mid x_U,c)$ per step.

\paragraph{Part 2 (Anchor exactness and staleness decomposition).}
Because the causal decoder conditions position $i$ on $(c, x_{<i})$ and defines a normalized distribution over $\mathcal{V}$, $\prod_{i=1}^S q^{(k)}_{\phi,i}(x_i\mid x_{<i},c)$ is an exact autoregressive distribution for every $k\in\{1,\dots,S\}$. Under stride $k$, DiffAR refreshes its bidirectional encoder at block-aligned anchor $a_k(i)=\lfloor(i-1)/k\rfloor k$ on $[x_{1:a_k(i)}, \textsc{[mask]}^{\times(S-a_k(i))}]$. At any refresh anchor $i = mk+1$ ($(i-1)\bmod k = 0$), the anchor satisfies $a_k(i) = mk = i-1 = a_1(i)$. Under stride-$k$ inference, the decoder re-prefills its intra-block noisy states over $1{:}i{-}1$ from the refreshed encoder output $H_n^{(0)}$ at each refresh boundary (Appendix~\ref{app:cost}). Consequently, both $H_n^{(0)}(1{:}i)$ and all intermediate decoder noisy states $H_n^{(\ell)}(1{:}i)$ ($\ell=1,\dots,D$) depend deterministically on the identical tuple $(c,\, x_{1:i-1},\, [x_{1:i-1},\,\textsc{[mask]}^{\times(S-i+1)}])$; hence $q^{(k)}_{\phi,i}(\cdot\mid x_{<i},c)\equiv q^{(1)}_{\phi,i}(\cdot\mid x_{<i},c)$ identically and $\delta_{\mathrm{stale}}(i;k)=\Delta_{\mathrm{stale}}(i,k)=0$. Defining $g_i:=\mathbb{E}_{p(X_{<i}\mid c)}[\mathrm{KL}(p_i\|q^{(1)}_{\phi,i})]\ge 0$, $\delta_{\mathrm{stale}}(i;k):=\mathbb{E}_{p(X_{<i}\mid c)}[\mathrm{KL}(q^{(1)}_{\phi,i}\|q^{(k)}_{\phi,i})]\ge 0$, and $\Delta_{\mathrm{stale}}(i,k):=\mathbb{E}_p[\log(q^{(1)}_{\phi,i}/q^{(k)}_{\phi,i})]$, writing $-\log q^{(k)}_{\phi,i} = -\log p_i + \log(p_i/q^{(1)}_{\phi,i}) + \log(q^{(1)}_{\phi,i}/q^{(k)}_{\phi,i})$ gives Eq.~\eqref{eq:strided-decomp}, and expanding $\mathbb{E}_p[\log(q^{(1)}_{\phi,i}/q^{(k)}_{\phi,i})]$ yields
\begin{align*}
&\Delta_{\mathrm{stale}}(i,k)
= \delta_{\mathrm{stale}}(i;k) \\
&\quad + \mathbb{E}_{p(X_{<i}\mid c)}\!\left[{\textstyle\sum_{v\in\mathcal{V}}}\big(p_i(v)-q^{(1)}_{\phi,i}(v)\big)\log\frac{q^{(1)}_{\phi,i}(v)}{q^{(k)}_{\phi,i}(v)}\right].
\end{align*}

\begin{table*}[t]
\centering
\caption{\textbf{Block-quartile rollout cross-entropies and corpus staleness confirm Proposition~\ref{prop:kl-decomp} across 1B and 16B.} Means across block offset $i{=}1$ and quartiles Q1--Q4 for 1B FineWeb-Edu ($64$ prefixes, $N{=}512$), 16B Dolma3/GSM8K ($32$ prefixes, $N{=}256$), and 16B Dolma3 4{,}096-token spans ($16$ windows, $S{=}64$).}
\label{tab:app-kl-decomp}
\scriptsize
\renewcommand{\arraystretch}{0.92}
\setlength{\tabcolsep}{2.2pt}
\begin{tabular*}{\textwidth}{@{\extracolsep{\fill}}lrrrrrr@{}}
\toprule
Series (experiment / metric) & $i{=}1$ & Q1 & Q2 & Q3 & Q4 & Mean \\
\midrule
\multicolumn{7}{@{}l}{\emph{Ancestral rollouts: 1B FineWeb-Edu ($K{=}32$, $S{=}128$, nats/tok)}} \\
GPT-1B $H(p_i)$ & 1.773 & 2.158 & 2.329 & 2.359 & 2.348 & 2.298 \\
Oracle ceiling $[\hat H_{\mathrm{LB}}, \hat H_{\mathrm{UB}}]$ & 1.773 & 4.248--4.643 & 5.751--6.544 & 5.927--6.800 & 5.979--6.881 & 5.476--6.217 \\
Prefix+CS ($k{=}128$) & 2.020 & 2.444 & 2.665 & 2.695 & 2.676 & 2.620 \\
Prefix+CS ($k{=}1$)   & 2.020 & 2.438 & 2.648 & 2.675 & 2.654 & 2.604 \\
DiffAR-1B ($k{=}128$) & 1.919 & 2.411 & 2.652 & 2.693 & 2.675 & 2.608 \\
DiffAR-1B ($k{=}8$)   & 1.919 & 2.411 & 2.633 & 2.663 & 2.641 & 2.587 \\
DiffAR-1B ($k{=}1$)   & 1.919 & 2.385 & 2.599 & 2.628 & 2.609 & 2.555 \\
\midrule
\multicolumn{7}{@{}l}{\emph{Ancestral rollouts: 16B Dolma3 pretraining and GSM8K midtraining ($K{=}32$, $S{=}64$, nats/tok)}} \\
Dolma3 AR-16B $H(p_i)$ & 1.677 & 2.044 & 2.220 & 2.275 & 2.302 & 2.210 \\
Dolma3 ceiling $[\hat H_{\mathrm{LB}}, \hat H_{\mathrm{UB}}]$ & 1.677 & 3.772--4.110 & 5.202--5.940 & 5.551--6.472 & 5.726--6.748 & 5.063--5.817 \\
Dolma3 DiffAR ($k{=}64$) & 1.923 & 2.341 & 2.576 & 2.668 & 2.717 & 2.576 \\
Dolma3 DiffAR ($k{=}8$)  & 1.923 & 2.341 & 2.546 & 2.627 & 2.674 & 2.547 \\
Dolma3 DiffAR ($k{=}1$)  & 1.923 & 2.311 & 2.518 & 2.604 & 2.650 & 2.521 \\
GSM8K AR-16B $H(p_i)$ & 2.529 & 1.368 & 0.840 & 0.780 & 0.869 & 0.964 \\
GSM8K ceiling $[\hat H_{\mathrm{LB}}, \hat H_{\mathrm{UB}}]$ & 2.529 & 3.319--3.499 & 3.781--4.149 & 4.004--4.488 & 4.283--4.896 & 3.847--4.258 \\
GSM8K DiffAR ($k{=}64$) & 2.749 & 1.580 & 1.024 & 0.974 & 1.067 & 1.162 \\
GSM8K DiffAR ($k{=}8$)  & 2.749 & 1.580 & 0.999 & 0.940 & 1.026 & 1.136 \\
GSM8K DiffAR ($k{=}1$)  & 2.749 & 1.553 & 0.988 & 0.926 & 1.011 & 1.120 \\
\midrule
\multicolumn{7}{@{}l}{\emph{Held-out 4{,}096-token Dolma3 self-consistency staleness $\delta_{\mathrm{stale}}(i;k)$ ($S{=}64$, nats/tok)}} \\
DiffAR-16B ($k{=}64$) & 0.000 & 0.118 & 0.189 & 0.209 & 0.228 & 0.186 \\
DiffAR-16B ($k{=}16$) & 0.000 & 0.118 & 0.123 & 0.123 & 0.125 & 0.122 \\
DiffAR-16B ($k{=}8$)  & 0.000 & 0.086 & 0.086 & 0.089 & 0.093 & 0.088 \\
\bottomrule
\end{tabular*}
\vspace{2pt}
{\footnotesize\raggedright Q1--Q4 average 8-token quarters across offsets 1--32 in the rollout panels (so $k{=}8$ matches $k{=}S$ on Q1 prior to its first refresh at $i{=}9$) and 16-token quarters across offsets 1--64 in the staleness panel (so $k{=}16$ matches $k{=}64$ on Q1 prior to $i{=}17$).\par}
\end{table*}

\paragraph{Two-sided parallel ceiling sandwich.}
Given $N$ i.i.d.\ ancestral rollouts $x^{(1)}_{1:K},\dots,\allowbreak x^{(N)}_{1:K}\sim p(\cdot\mid c)$ with conditional next-token vectors $p_i^{(n)}(\cdot):=p_i(\cdot\mid x^{(n)}_{<i},c)$, define $\hat m_i^{(N)}:=\frac{1}{N}\sum_{n=1}^N p_i^{(n)}$, leave-one-out $\hat m_i^{(-n)}:=\frac{1}{N-1}\sum_{m\neq n} p_i^{(m)}$, and the two-sided plug-in estimators $\hat H_{\mathrm{LB}}^{(N)}(m_i):=H(\hat m_i^{(N)})$ and $\hat H_{\mathrm{UB}}^{(N)}(m_i):=\frac{1}{N}\sum_{n=1}^N\big({-}\sum_v p_i^{(n)}(v)\log\hat m_i^{(-n)}(v)\big)$. Because $\mathbb{E}[\hat m_i^{(N)}]=m_i$, $\mathbb{E}[p_i^{(n)}]=m_i$, and $p_i^{(n)}$ is independent of $\hat m_i^{(-n)}$, strict concavity of Shannon entropy $H$ and Gibbs' inequality yield
\begin{equation*}
\begin{aligned}
&\mathbb{E}[\hat H_{\mathrm{LB}}^{(N)}(m_i)] \\
&\;= \mathbb{E}[H(\hat m_i^{(N)})] \\
&\;= H(m_i) - \mathbb{E}[\mathrm{KL}(\hat m_i^{(N)}\|m_i)] \le H(m_i), \\
&\mathbb{E}[\hat H_{\mathrm{UB}}^{(N)}(m_i)] \\
&\;= \mathbb{E}\big[{-}{\textstyle\sum_v} p_i^{(n)}(v)\log\hat m_i^{(-n)}(v)\big] \\
&\;= H(m_i) + \mathbb{E}[\mathrm{KL}(m_i\|\hat m_i^{(N-1)})] \ge H(m_i).
\end{aligned}
\end{equation*} At $i{=}1$, $p_1^{(n)}=p_1=m_1$ for all $n$, so $\hat H_{\mathrm{LB}}^{(N)}(m_1)=\allowbreak\hat H_{\mathrm{UB}}^{(N)}(m_1)=\allowbreak H(p_1\mid c)$ with zero Monte Carlo variance. Table~\ref{tab:app-kl-decomp} summarizes the measured block-quartile profiles behind Figure~\ref{fig:kl-decomp}.

\section{Dual-Stream Loss Details}
\label{app:ds-loss}

\subsection{Corruption Process}
For every block $b$ we draw a diffusion time $t_b\sim\mathcal{U}(0,1)$ independently and replace each token of the block by \textsc{[mask]} independently with probability $t_b$. If no position of the block was masked, one position is chosen uniformly at random and masked. The forced mask guarantees that every block contributes a denoising signal and that information must pass through the decoder. The default corruption mode, used by every main run, is this \emph{random mask}; the alternatives (block-causal, mixed) are studied in Appendix~\ref{app:ablation-corruption}. Here $t_b$ is the per-block draw of the diffusion time $t$ of \S\ref{sec:method-objective}: under the log-linear schedule $s_t=1-t$, the masking probability is $t_b=1-s_t$ and drawing $t_b$ uniformly is uniform in the masking rate.

\subsection{Dual-Stream Labels}
Let $x_{1:L}$ be the clean sequence and $z$ the corrupted noisy input. The encoder sees the fused $[\text{clean}\mid\text{noisy}]=[x;z]$, the decoder queries are the encoder outputs $Q=[H_c\mid H_n]$, and the decoder key/value prefix is the clean token embedding sequence. The decoder is trained on the concatenated label sequence $[\tilde{y}_c\mid \tilde{y}_n]$ of length $2L$:
\begin{equation}
\tilde{y}_c = [\,x_2, x_3, \dots, x_L, x_L\,],
\qquad
\tilde{y}_n = x_{1:L}.
\label{eq:ds-labels}
\end{equation}
The clean stream uses next-token labels (the final position carries a dummy label that is masked out), while the noisy stream predicts the clean token at each position. The corresponding loss masks are
\begin{equation}
\omega_{c} = [\,1,\dots,1,0\,],
\qquad
\omega_{n} = \xi,
\label{eq:ds-loss-mask}
\end{equation}
where $\mathbf{1}[\cdot]$ is the indicator function and $\xi_j = \mathbf{1}[z_j=\textsc{[mask]}]$ marks the masked positions. The clean stream needs no masking beyond the final position. With the token-causal clean encoder and decoder rules of Table~\ref{tab:masks}, position $i$ cannot see $x_{i+1}$, so every clean position is a legitimate next-token prediction.

\subsection{Per-Stream Balanced Loss}
In loss-mask notation equivalent to Eq.~\eqref{eq:ds-streams} (\S\ref{sec:method-objective}), the two per-stream cross-entropies from the single dual-stream decoder pass are
\begin{align}
\mathcal{L}_c &= -\frac{1}{\sum_{j=1}^{L} \omega_{c,j}}\sum_{j=1}^{L}\omega_{c,j}
   \log p_\theta\big(\tilde{y}_{c,j}\mid x_{\le j}\big),
\nonumber\\
\mathcal{L}_n &= -\frac{1}{\sum_{j=1}^{L} \omega_{n,j}}\sum_{j=1}^{L}\omega_{n,j}
   \log p_\theta\big(x_j \mid \mathcal{C}_j\big),
\label{eq:app-ds-streams}
\end{align}
which combine into $\mathcal{L}_{DS}$ via Eq.~\eqref{eq:ds-loss} (\S\ref{sec:method-objective}). Here $\mathcal{C}_j$ is the subset of the three-stream decoder context $[p;H_c;H_n]$ visible to noisy query $j$ under Table~\ref{tab:masks}. Each stream is averaged over \emph{its own} supervised positions before weighting, so $w_c:w_n$ controls the share of the two objectives regardless of how many tokens are masked. A token-level average would let the clean stream (all $L-1$ positions) swamp the noisy stream (on average $\mathbb{E}[t_b]\,L=L/2$ positions).

\paragraph{Weights.}
The 16B main model uses $w_c:w_n=2{:}1$ (clean:noisy). The 1B ablation sweeps the weight at fixed split ($E{=}9,D{=}10$) and the ordering is $2{:}1 > 1{:}1 > 1{:}2$, i.e.\ over-weighting the AR clean stream helps and over-weighting the noisy stream hurts. The $2{:}1$ point is the only 1B configuration that exceeds the GPT-1B baseline on all six tasks, by $+0.82$ on PIQA to $+2.68$ on WinoGrande (Table~\ref{tab:app-cond}); the same weight is used for the 16B model. The $14/5$ depth-split runs of Appendix~\ref{app:cost}, including their Prefix+CS+AR row, are trained at $1{:}1$.

\subsection{Masked-Only Cross-Entropy}
All main runs restrict the denoising term to masked positions ($\omega_n=\xi$), for three reasons. (i)~\emph{No trivial copies}: at an unmasked noisy position the ground-truth token is literally present in the encoder input, so the loss there is largely solvable by copying and adds no denoising signal. (ii)~\emph{Inference alignment}: at generation time the noisy block holds emitted tokens strictly before $j$ and \textsc{[mask]} on suffix positions $\ge j$. Under uniform-rate sampling with forced masking, the fully masked block ($j{=}1$) has probability $1/(S{+}1)$ and the single-mask end ($j{=}S$) has $2/(S(S{+}1))$. Interior suffix-masked patterns ($1/((S{+}1)\binom{S}{j-1})$) are vanishingly rare near $j{\approx}S/2$. Intermediate strides generalize across random mask subsets at matching mask rates while conditioning on exact $x_{<j}$ via $\mathrm{emb}(p)$. (iii)~\emph{Signal concentration}: the gradient of the noisy stream is spent on positions whose answer is genuinely unknown. The clean stream is unaffected by this restriction and still supervises every clean position, because its next-token targets are never revealed by the mask.

\subsection{Comparability with the AR Loss}
Both streams come from one encoder forward and one dual-stream decoder forward. Cross-entropy is evaluated at the $2L$ decoder queries and split by stream, implementing Eqs.~\eqref{eq:ds-labels}--\eqref{eq:app-ds-streams} and~\eqref{eq:ds-loss} literally.

\paragraph{Comparability of the clean-stream loss.}
Because $\mathcal{L}_c$ is a pure autoregressive next-token cross-entropy (CE) over the clean sequence, it is directly comparable to the AR baseline's language-model loss at the same token budget. This is the comparison reported in Table~\ref{tab:loss-parity} ($1.8303$ vs.\ $1.8106$ on the last 100 iterations). The combined dual-stream loss (${\approx}1.66$) and the noisy-stream loss ($1.32$) are not comparable to AR loss and are never used for cross-model comparison.

\section{Attention Masks}
\label{app:masks}

A mask is a binary matrix $M$ with $M(q,r)=1$ iff query $q$ is allowed to attend to key $r$. Positions are indexed from $1$ as in the body, and $b_i=\mathrm{blk}(i)=\lfloor (i-1)/S\rfloor$ is the block index of position $i$. The encoder mask is defined on the fused $[\text{clean} \mid \text{noisy}]$ stream and the decoder mask on its three streams. Let $H_c^{(0)}=H_c$ and $H_n^{(0)}=H_n$ denote the encoder latents, and let $H_c^{(\ell)}$ and $H_n^{(\ell)}$ denote the clean and noisy decoder states after layer $\ell$. Each decoder layer performs one fused attention. The queries are the two current streams, $Q=[H_c^{(\ell-1)} \mid H_n^{(\ell-1)}]$ (length $2L$). The key/value streams are the prefix embeddings, fixed across layers, followed by those same current streams, $KV=[\mathrm{emb}(p) \mid H_c^{(\ell-1)} \mid H_n^{(\ell-1)}]$ (length $3L$), where $p$ is the ground-truth token sequence during training and the generated sequence at inference. All streams reset rotary position indices to $1,\dots,L$. Because the same mask applies at every layer, one mask serves the whole stack. Table~\ref{tab:masks} lists the encoder and decoder predicates of Prefix+CS+AR, and Figure~\ref{fig:arch}(b) shows the resulting matrices for $L{=}6, S{=}3$. Denoising-only variants differ only in the clean$\to$clean block, which is block-causal because their clean stream carries no next-token target.

\begin{table}[t]
\centering
\caption{\textbf{Block-structured masks prevent every query from attending its target token.} Allowed attention pairs ($M{=}1$) for clean query $i$, noisy query $j$, and key $r$ ($b_u=\lfloor(u-1)/S\rfloor$) in DiffAR (Prefix+CS+AR; Appendix~\ref{app:ablation-conditioning}). Denoising-only variants replace clean$\to$clean with $\mathbf{1}[b_i\ge b_r]$.}
\label{tab:masks}
\footnotesize
\setlength{\tabcolsep}{2.2pt}
\begin{tabular*}{\columnwidth}{@{\extracolsep{\fill}}ll@{\hspace{1.2em}}ll@{}}
\toprule
\multicolumn{2}{@{}l}{\emph{Encoder}} & \multicolumn{2}{l@{}}{\emph{Decoder (Prefix+CS+AR)}} \\
Query $\to$ key & Allowed & Query $\to$ key & Allowed \\
\midrule
clean $\to$ clean & $\mathbf{1}[i\ge r]$ & clean $\to$ prefix & $0$ \\
clean $\to$ noisy & $0$ & clean $\to$ clean & $\mathbf{1}[i\ge r]$ \\
noisy $\to$ clean & $\mathbf{1}[b_j>b_r]$ & clean $\to$ noisy & $0$ \\
noisy $\to$ noisy & $\mathbf{1}[b_j=b_r]$ & noisy $\to$ prefix & $\mathbf{1}[b_j{=}b_r,\,j{>}r]$ \\
 & & noisy $\to$ clean & $\mathbf{1}[b_j>b_r]$ \\
 & & noisy $\to$ noisy & $\mathbf{1}[b_j{=}b_r,\,j{\ge}r]$ \\
\bottomrule
\end{tabular*}
\end{table}

Reading off Table~\ref{tab:masks}, a clean query sees only the clean stream token-causally and therefore forms a valid next-token predictor, while a noisy query never reaches the clean latent of its own block (\S\ref{sec:method-masks} gives the resulting exactness argument). A completed clean block attends neither noisy tokens nor later clean tokens, so its encoder key--value pairs are final; that property makes the encoder cache of Appendix~\ref{app:cost} sound.

With clean compression at rate $d$ ($d\,|\,S$), the clean stream shortens to $L/d$ latents ($1,\dots,L/d$), with latent $i$ spanning chunk $\{(i{-}1)d{+}1,\dots,id\}$ in block $\lfloor(i{-}1)/(S/d)\rfloor$. Clean block indices in Table~\ref{tab:masks} use this compressed block index, while the noisy stream remains at token resolution.

The same allowed-set predicates are realized by three attention backends: a dense boolean mask, a FlexAttention block mask~\citep{dong2024flexattention}, and MagiAttention attention ranges, and we verify that they agree element-wise. Consistently, 100B-token runs that differ only in the backend reach the same validation loss within $0.002$ nats and the same HellaSwag score within $0.1$ points (Table~\ref{tab:app-backend-runs}).

\section{Additional Results}
\label{app:ablations}

Unless a table says otherwise, the ablations use the 1B suite of Table~\ref{tab:app-config}: 19-layer dense models trained on 100B FineWeb-Edu tokens with $S{=}128$, scored with CTF-$k{=}1$ at iteration 47{,}684. Validation losses are masked-only denoising cross-entropies, comparable only within the same objective and conditioning. The weighted dual-stream totals of Prefix+CS+AR ($^{\ddagger}$) and the full-token AR cross-entropy of GPT-1B ($^{\dagger}$) are not comparable to them, so those rows are compared downstream.

\subsection{Decoder Conditioning}
\label{app:ablation-conditioning}

\begin{figure*}[t]
    \centering
    \includegraphics[width=1.0\textwidth]{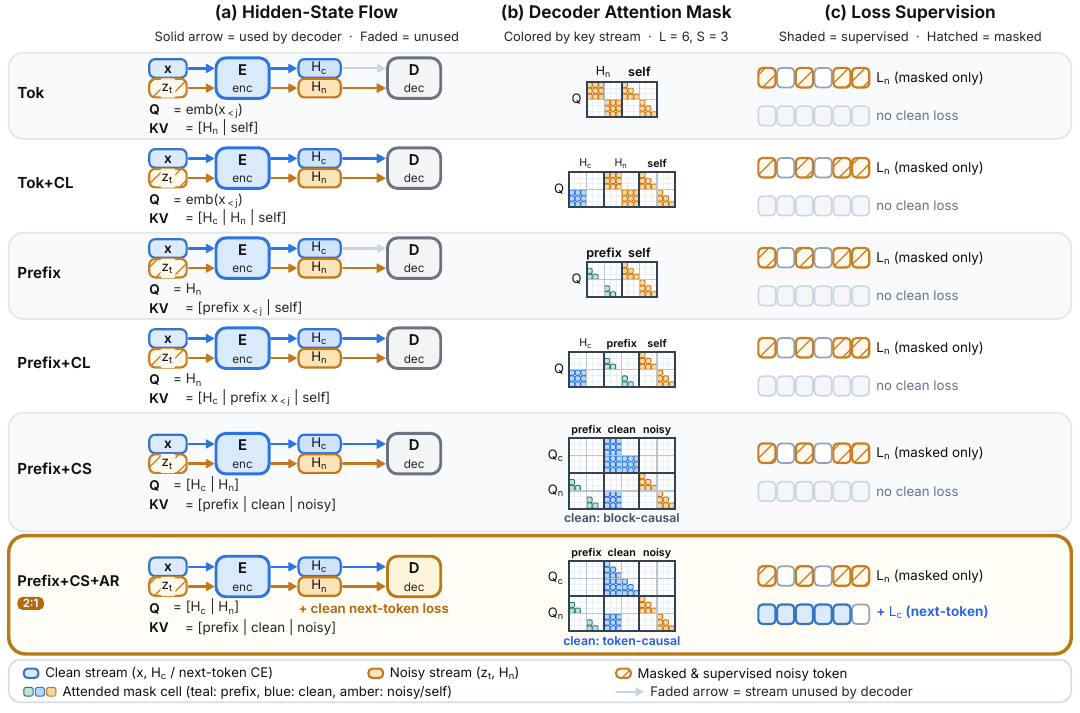}
    \caption{\textbf{The six conditioning variants differ in what the decoder sees and where it is supervised.} One row per variant ($L{=}6, S{=}3$): (a)~hidden-state flow into the decoder (faded arrows mark unused streams), (b)~decoder attention mask colored by key stream, and (c)~supervised token positions.}
    \label{fig:conditioning}
\end{figure*}

The 1B ablations of \S\ref{sec:res-conditioning} name decoder-conditioning variants by the streams they enable. In \emph{Tok}, the decoder queries are the shifted token embeddings $\mathrm{emb}(x_{<j})$ and its key/value holds the current block's noisy latents $H_n$. There is no separate token prefix, yet the token queries still attend causally over earlier in-block tokens. \emph{Prefix} instead uses the noisy latents $H_n$ as queries and the same-block causal token prefix $p$ as key/value. \emph{CL} adds earlier blocks' raw clean latents $H_c$ to the decoder key/value (Tok+CL and Prefix+CL, i.e.\ clean latents in KV). \emph{CS} passes the clean stream through the decoder as a second query stream attended by noisy queries (Prefix+CS, clean stream as queries). The suffix \emph{AR} makes two coupled changes: the clean stream becomes token-causal in both stacks (blocking $x_{i+1}$ at position $i$) and carries a next-token loss. Together they form the dual-stream objective of \S\ref{sec:method-objective}, matching the joint next-token and denoising objective of Block Diffusion~\citep{arriola2025bd3lm}. All variants share the encoder, which always receives the fused $[\text{clean}\mid\text{noisy}]$ streams. Its clean stream is block-causal for denoising-only variants and token-causal only for Prefix+CS+AR, because a next-token query cannot attend its own target token. The variants therefore differ only in decoder conditioning along three axes (Figure~\ref{fig:conditioning}, Table~\ref{tab:app-cond}). First, the decoder query is a noisy latent $H_n$, a token embedding $\mathrm{emb}(x_{<j})$, or the pair $[H_c\mid H_n]$. Second, the key/value context draws on current-block noisy latents, earlier-block raw clean latents $H_c$, the token prefix, and decoder clean states $H_c^{(\ell)}$. Third, supervision applies either a masked-only denoising loss or the dual-stream objective.

In Figure~\ref{fig:conditioning}, \emph{prefix} denotes the same-block earlier tokens exposed from $p$ by the decoder mask (ground-truth tokens at training, generated tokens at inference) and $H_c$/$H_n$ are the encoder clean/noisy latents of earlier/current blocks. Noisy queries attend $H_c^{(\ell)}$ from strictly earlier blocks only and $H_n^{(\ell)}$ causally within the current block; causal self-attention over same-block decoder noisy states appears as \emph{self} in single-query rows and \emph{noisy} in two-query rows.

\begin{table*}[t]
\centering
\caption{\textbf{Among $9/10$ variants only the dual-stream objective with clean-stream weight at least one half exceeds GPT-1B ($51.79\%$).} Decoder conditioning and loss-weight sweep at 1B ($S{=}128$, CTF-$k{=}1$). HS = HellaSwag, ARC-E/C = ARC-Easy/Challenge, OBQA = OpenBookQA, WG = WinoGrande, and Avg.\ is the unweighted mean of the six 0-shot accuracies (\%); bold marks the best per column among comparable values within each depth-split panel.}
\label{tab:app-cond}\label{tab:conditioning}
\small
\renewcommand{\arraystretch}{0.90}
\setlength{\tabcolsep}{2.2pt}
\begin{tabular*}{\textwidth}{@{\extracolsep{\fill}}lrrrrrrrr@{}}
\toprule
 & & \multicolumn{7}{c}{Zero-shot accuracy (\%)} \\
\cmidrule(lr){3-9}
Conditioning & Val loss (nats) & HS & PIQA & ARC-E & ARC-C & OBQA & WG & Avg. \\
\midrule
\multicolumn{9}{@{}l}{\emph{$E{=}9$, $D{=}10$}} \\
Tok                & 1.505 & 47.09 & 69.53 & 57.37 & 31.74 & 37.40 & 54.46 & 49.60 \\
Tok+CL             & \textbf{1.458} & 48.83 & 68.44 & 58.50 & 30.80 & 37.80 & 53.51 & 49.65 \\
Prefix             & 1.531 & 47.92 & 69.70 & 56.90 & 32.42 & 35.80 & 54.22 & 49.49 \\
Prefix+CL          & 1.475 & 49.57 & 69.59 & 59.01 & 33.02 & 35.80 & 53.99 & 50.16 \\
Prefix+CS          & 1.486 & 49.28 & 69.10 & 58.67 & 32.68 & 36.00 & 53.20 & 49.82 \\
Prefix+CS+AR (1:2) & 1.723$^{\ddagger}$ & 51.93 & 70.08 & 61.03 & 35.32 & 37.00 & 53.67 & 51.51 \\
Prefix+CS+AR (1:1) & 1.833$^{\ddagger}$ & 52.92 & 71.44 & 62.16 & 35.58 & 38.80 & 54.62 & 52.59 \\
Prefix+CS+AR (2:1) & 1.932$^{\ddagger}$ & \textbf{53.43} & \textbf{71.98} & \textbf{63.72} & \textbf{36.60} & \textbf{39.20} & \textbf{55.96} & \textbf{53.48} \\
\midrule
\multicolumn{9}{@{}l}{\emph{Reference: GPT-1B (19-layer AR)}} \\
GPT-1B            & 2.135$^{\dagger}$ & 51.88 & 71.16 & 62.33 & 34.47 & 37.60 & 53.28 & 51.79 \\
\midrule
\multicolumn{9}{@{}l}{\emph{$E{=}14$, $D{=}5$}} \\
Tok                & 1.601 & 42.02 & 67.14 & 53.20 & 29.44 & 33.00 & 51.22 & 46.00 \\
Prefix             & 1.592 & 45.91 & 67.36 & 55.81 & 31.48 & 35.20 & 53.75 & 48.25 \\
Prefix+CL          & \textbf{1.551} & 47.01 & 68.61 & 57.20 & 31.06 & 33.60 & 54.85 & 48.72 \\
Prefix+CS+AR (1:1) & 1.882$^{\ddagger}$ & \textbf{51.44} & \textbf{70.84} & \textbf{61.62} & \textbf{34.81} & \textbf{37.60} & \textbf{55.33} & \textbf{51.94} \\
\bottomrule
\end{tabular*}

\vspace{2pt}
\begin{minipage}{\linewidth}
\footnotesize
$^{\ddagger}$ Weighted dual-stream total; $^{\dagger}$ full-token AR cross-entropy. Neither is comparable to the masked-only denoising losses in the same column.
\end{minipage}
\end{table*}

\paragraph{Ablation path.}
Figure~\ref{fig:cond-path} arranges these runs along one path: clean latents first enter the key/value context to form Tok+CL from Tok and Prefix+CL from Prefix. Promoting the clean stream to a query stream then forms Prefix+CS, and supervising that stream forms Prefix+CS+AR. This final step lifts the six-task average from $49.82$ to $52.59$ at $1{:}1$ and $53.48$ at $2{:}1$ (Table~\ref{tab:app-cond}). HellaSwag reproduces the same gap between the denoising-only band and the dual-stream models, but the order inside the band is not stable across tasks, so we compare variants on the six-task average. At $1{:}1$, the model wins five of six tasks and trails only on ARC-Easy ($62.16$ vs.\ $62.33$). At $2{:}1$, it is the sole 1B configuration exceeding GPT-1B across all six tasks. The same gap between denoising-only and dual-stream variants holds at the thinner $E{=}14,D{=}5$ decoder (Table~\ref{tab:app-cond}). Training loss does not rank these objectives: the variant with the best single-stream validation loss trails Prefix+CS+AR by $4.6$ HellaSwag points, so we compare objectives downstream.

\subsection{Encoder--Decoder Depth Split}
\label{app:ablation-ratio}\label{sec:res-ratio}

Splits are written $E/D$, e.g.\ $14/5$ for $E{=}14,D{=}5$. Table~\ref{tab:ratio} lists the token-refresh quality of the split runs; Figure~\ref{fig:1b-pareto} (Appendix~\ref{app:cost}) plots matched-stride six-task accuracy against decode throughput, and Table~\ref{tab:app-speed} reports the full throughput breakdown.

\begin{table}[!b]
\centering
\caption{\textbf{Deepening the decoder lowers validation loss, but downstream accuracy does not follow.} 1B, 19 layers, by split $E/D$ ($S{=}128$ unless noted), iteration 47{,}684. Val loss is in nats, HS is CTF-$k{=}1$ HellaSwag (\%), and Avg.\ is the six-task mean (\%).}
\label{tab:ratio}
\footnotesize
\setlength{\tabcolsep}{2.2pt}
\renewcommand{\arraystretch}{0.95}
\begin{tabular*}{\columnwidth}{@{\extracolsep{\fill}}llrrr@{}}
\toprule
Split & Cond. & Val loss & HS (\%) & Avg.\ (\%) \\
\midrule
\multicolumn{5}{@{}l}{\emph{Uncompressed splits}} \\
5/14          & Tok                 & \textbf{1.461} & 50.05 & 51.20 \\
5/14          & Prefix+CL           & 1.470 & 49.20 & 50.35 \\
5/14          & Prefix              & 1.516 & 48.01 & 49.32 \\
9/10          & Tok                 & 1.505 & 47.09 & 49.60 \\
9/10          & Prefix+CL           & 1.475 & 49.57 & 50.16 \\
9/10          & Prefix+CS+AR (1:1)  & 1.833$^{\ddagger}$ & 52.92 & 52.59 \\
9/10          & Prefix+CS+AR (2:1)  & 1.932$^{\ddagger}$ & \textbf{53.43} & \textbf{53.48} \\
14/5          & Tok                 & 1.601 & 42.02 & 46.00 \\
14/5          & Prefix+CL           & 1.551 & 47.01 & 48.72 \\
14/5          & Prefix+CS+AR (1:1)  & 1.882$^{\ddagger}$ & 51.44 & 51.94 \\
\midrule
\multicolumn{5}{@{}l}{\emph{Compression, block-size, and attention-backend variants}} \\
5/14 ($S{=}64$) & Tok  & 1.491 & 50.16 & 51.58 \\
5/14 ($S{=}64$) & Prefix  & 1.568  & 46.61 & 49.53 \\
5/14          & Prefix+c4    & 1.531  & 48.36 & 50.08 \\
5/14          & Prefix+CL+c8 & 1.526  & --    & --    \\
12/7$^{\ast}$ & Prefix+CL & 1.562 & 46.40 & 48.58 \\
\midrule
GPT-1B & AR & 2.135$^{\dagger}$ & 51.88 & 51.79 \\
\bottomrule
\end{tabular*}

\vspace{2pt}
\begin{minipage}{\linewidth}
\footnotesize
$^{\dagger}$ Full-token AR CE; $^{\ddagger}$ weighted dual-stream total (clean $+$ noisy); neither is comparable to the masked-only losses above. $^{\ast}$ The 12/7 run adds c8 compression, MLA, and the FlexAttention backend; shown for context, not as a point on the depth-split trade-off. Bold = best per column among comparable values; ``--'' = not evaluated.
\end{minipage}
\end{table}

\paragraph{Validation loss and depth.}
On the single-stream objectives, validation loss improves monotonically as the decoder deepens ($1.551$ at $14/5$ to $1.470$ at $5/14$ for Prefix+CL), while the $S\to\infty$ depth-only limit of Appendix~\ref{app:cost} falls from $3.80\times$ to $1.36\times$ over the same splits.

\paragraph{Downstream accuracy and depth.}
Downstream accuracy does not follow decoder depth the way validation loss does. Depth moves the Tok variant much more than the Prefix variants: Tok rises from $46.00$ at $E{=}14,D{=}5$ to $51.20$ at $E{=}5,D{=}14$ on the six-task average, consistent with its teacher-forced token input letting the decoder do AR-like work. By contrast, Prefix and Prefix+CL stay flat between $9/10$ and $5/14$ and lose more at the thinnest decoder. Under Prefix+CL, HellaSwag puts the deepest-decoder split $5/14$ ($49.20$) below $9/10$ ($49.57$), while the two deep-decoder splits stay within $0.2$ points on the six-task average ($50.35$ vs.\ $50.16$). AR supervision recovers that loss: at $14/5$ Prefix+CS+AR (1:1) reaches $51.94$, $3.2$ points above the same-split Prefix+CL. Differences below ${\sim}0.5$ points are within re-evaluation jitter (estimated from one repeated evaluation; Appendix~\ref{app:eval}), and we do not interpret them. The 16B split, 13 encoder and 14 decoder layers, sits near the middle of this trade-off.

\subsection{Block Size}
\label{app:ablation-block}\label{sec:res-block}

\begin{table}[t]
\centering
\caption{\textbf{Block size leaves validation loss within $0.03$ nats and shortens each training iteration.} (a)~Tok runs at $E{=}14$, $D{=}5$ by block size; s/iter is wall-clock seconds per training iteration. (b)~Fixed-recipe pairs that differ only in $S$; HellaSwag (HS) and six-task 0-shot average (CTF-$k{=}1$, iteration 47{,}684).}
\label{tab:app-block}
\footnotesize
\renewcommand{\arraystretch}{0.92}
\setlength{\tabcolsep}{2.2pt}

\noindent\textbf{(a) Block-size training sweep ($E{=}14$, $D{=}5$, Tok)}\\[2pt]
\begin{tabular*}{\columnwidth}{@{\extracolsep{\fill}}lrr@{}}
\toprule
$S$ & Val loss (nats) & s/iter \\
\midrule
128 & 1.597 & 0.874 \\
256 & 1.610 & 0.849 \\
512 & \textbf{1.583} & \textbf{0.835} \\
\bottomrule
\end{tabular*}

\vspace{5pt}
\noindent\textbf{(b) Fixed-recipe downstream pairs}\\[2pt]
\begin{tabular*}{\columnwidth}{@{\extracolsep{\fill}}lrrr@{}}
\toprule
Recipe & $S$ & HS (\%) & Avg.\ (\%) \\
\midrule
$E{=}14$, $D{=}5$, Prefix        & 64  & 46.92 & 48.24 \\
$E{=}14$, $D{=}5$, Prefix        & 128 & 45.91 & 48.25 \\
\cmidrule(lr){1-4}
$E{=}14$, $D{=}5$, Tok           & 64  & 41.31 & 46.22 \\
$E{=}14$, $D{=}5$, Tok           & 128 & 42.02 & 46.00 \\
\cmidrule(lr){1-4}
$E{=}9$, $D{=}10$, Prefix+c8     & 128 & 45.68 & 48.72 \\
$E{=}9$, $D{=}10$, Prefix+c8     & 256 & 47.11 & 49.11 \\
\bottomrule
\end{tabular*}

\vspace{2pt}
\begin{minipage}{\linewidth}
\footnotesize
Bold = best in panel~(a). The $S{=}128$ sweep run in~(a) is a separate training run from the panel~(b) pair (HS $42.22\%$, Avg.\ $46.77\%$; $S{\in}\{256,512\}$ kept validation loss only). Over the three pairs in~(b), the six-task average moves by $+0.01$, $-0.22$, and $+0.39$ points and HellaSwag by $-1.01$, $+0.71$, and $+1.43$ points (larger minus smaller $S$).
\end{minipage}
\end{table}

Validation loss is flat within $0.03$ nats and not monotone in $S$, and under token refresh the fixed-recipe pairs move by at most $0.39$ points on the six-task average (HellaSwag by up to $1.4$), while under block refresh ($k{=}S$), $S$ bounds encoder staleness. The $S{=}256$ and $S{=}512$ runs kept no weights and have validation loss only; the panel~(a) $S{=}128$ entry is a separate training run from the panel~(b) pair. At fixed configuration, wall-clock time per iteration falls with $S$, a $4.6\%$ throughput gain from $S{=}128$ to $S{=}512$ (Table~\ref{tab:app-block}), because a larger block amortizes the per-block encoder pass over more tokens. The 1B default is $S{=}128$, and the 16B model uses $S{=}64$, where the amortized encoder depth $E/S \approx 0.20$ is already under $1.5\%$ of the $14$-layer decoder while halving partial-block overhead.

\subsection{Corruption Process}
\label{app:ablation-corruption}

\begin{table}[tb]
\centering
\caption{\textbf{The corruption pattern changes the loss far more than the downstream score.} Validation loss (nats) and CTF-$k{=}1$ HellaSwag (HS, \%) at iteration 47{,}684. Top: $E{=}9$, $D{=}10$, $S{=}128$, Prefix+CL with c8 compression. Bottom: initial Tok runs at $S{=}64$. Bold marks the best per column within each panel; dash = not evaluated.}
\label{tab:app-corruption}
\footnotesize
\setlength{\tabcolsep}{2.2pt}
\begin{tabular*}{\columnwidth}{@{\extracolsep{\fill}}lrr@{}}
\toprule
Corruption & Val loss (nats) & HS (\%) \\
\midrule
\multicolumn{3}{@{}l}{\emph{$E{=}9$, $D{=}10$, $S{=}128$, Prefix+CL, \textup{c8}}} \\
random mask        & \textbf{1.538} & 47.24 \\
mixed ($p{=}0.8$) & 1.707 & \textbf{47.69} \\
block causal       & 2.289 & 46.73 \\
\midrule
\multicolumn{3}{@{}l}{\emph{$E{=}9$, $D{=}10$, $S{=}64$, Tok}} \\
random mask        & \textbf{1.503} & 48.85 \\
block causal       & 2.248 & -- \\
\bottomrule
\end{tabular*}

\vspace{2pt}
\begin{minipage}{\linewidth}
\footnotesize
mixed ($p{=}0.8$): random mask in $80\%$ of blocks, block-causal suffix mask in the rest.
\end{minipage}
\end{table}

Block-causal corruption cuts each block at a random point and masks the whole suffix. It raises the denoising loss by about $0.75$ nats while moving HellaSwag by about half a point (Table~\ref{tab:app-corruption}). Masking the entire suffix removes future-token side information $x_{>j}$ available to random masks during training, inflating cross-entropy without collapsing the representation. We did not evaluate the $S{=}64$ block-causal run downstream. All main runs therefore use random-mask corruption.

\subsection{Clean-Stream Compression}
\label{app:ablation-compression}

\begin{table}[tb]
\centering
\caption{\textbf{Clean-stream compression costs quality, and c4 costs least among the compressed rates.} $E{=}9$, $D{=}10$, $S{=}128$, Prefix conditioning; rate $d{=}1$ is the uncompressed run and c4/c8/c16/c32 a one-layer Q-Former. HS is CTF-$k{=}1$ HellaSwag.}
\label{tab:app-compression}
\footnotesize
\setlength{\tabcolsep}{2.2pt}
\begin{tabular*}{\columnwidth}{@{\extracolsep{\fill}}lrr@{}}
\toprule
Clean compression & Val loss (nats) & HS (\%) \\
\midrule
none ($d{=}1$) & \textbf{1.531} & \textbf{47.92} \\
c4             & 1.553 & 46.64 \\
c8             & 1.582 & 45.68 \\
c16            & 1.603 & --    \\
c32            & 1.624 & --    \\
\bottomrule
\end{tabular*}

\vspace{2pt}
\begin{minipage}{\linewidth}
\footnotesize
Bold = best per column; ``--'' = no downstream evaluation (validation loss only).
\end{minipage}
\end{table}

For a cheaper encoder pass, the clean stream can be compressed by a factor $d$ before the encoder; the pooler is either linear or Q-Former-style, in which learned queries attend only to their own $d$-token chunk. Only the clean stream is compressed, since it represents the prefix that grows during generation; the noisy stream and decoder remain at token resolution. The cost grows with the rate (Table~\ref{tab:app-compression}): c4 stays within $0.03$ nats and $1.3$ HellaSwag points of the uncompressed model, and doubling the rate to c8 costs about another point. At the speed-oriented $E{=}14,D{=}5$ split, Prefix+c4 is the $3.93\times$ point of Figure~\ref{fig:1b-pareto}, and the compressed rows of Table~\ref{tab:ratio} extend the sweep to $5/14$. The 16B main model uses no compression.

\subsection{Attention Backends and MLA}
\label{app:ablation-backend}

Under MagiAttention and FlexAttention, the two non-MLA rows, the same recipe agrees to within $0.002$ nats and $0.08$ HellaSwag points; adding MLA (dense, Flex) stays within $0.01$ nats and about half a HellaSwag point (Table~\ref{tab:app-backend-runs}), all within evaluation noise (Appendix~\ref{app:eval}). Because MLA changes neither loss nor score at 1B, the ablations use the non-MLA dense backbone of the 1B baseline, while the 16B model, whose AR baseline is an MLA$+$MoE backbone, uses MLA with the FlexAttention backend.

\begin{table}[t]
\centering
\caption{\textbf{Backend and MLA choice leave 1B quality unchanged.} Same recipe ($E{=}9$, $D{=}10$, Prefix+CL, c8, $S{=}128$, 100B tokens) under each attention backend; validation loss is masked-only cross-entropy, HS is CTF-$k{=}1$ HellaSwag at iteration 47{,}684. ``Magi'' = MagiAttention; dash = no downstream evaluation.}
\label{tab:app-backend-runs}
\footnotesize
\setlength{\tabcolsep}{2.2pt}
\begin{tabular*}{\columnwidth}{@{\extracolsep{\fill}}llrr@{}}
\toprule
Backend & MLA & Val loss (nats) & HS (\%) \\
\midrule
Magi  & no  & 1.538 & 47.24 \\
Flex  & no  & 1.537 & 47.16 \\
dense & yes & 1.544 & 47.68 \\
Flex  & yes & 1.546 & -- \\
\bottomrule
\end{tabular*}
\end{table}

\setcounter{topnumber}{1}
\subsection{Loss Parity at 16B}
\label{app:ablation-loss-parity}

\begin{table}[t]
\centering
\caption{\textbf{DiffAR's clean-stream loss tracks the AR baseline's at 16B.} Both are pure AR next-token cross-entropies (nats) at the same token budget, so they are directly comparable; bold marks lower (better) loss per row.}
\label{tab:loss-parity}
\small
\setlength{\tabcolsep}{2.2pt}
\begin{tabular*}{\columnwidth}{@{\extracolsep{\fill}}lrr@{}}
\toprule
Metric (nats) & DiffAR clean stream & AR baseline \\
\midrule
Final loss (iter 143{,}052) & 1.8460 & \textbf{1.8279} \\
Last-100-iteration mean & 1.8303 & \textbf{1.8106} \\
\bottomrule
\end{tabular*}
\end{table}

\begin{table}[t]
\centering
\caption{\textbf{On held-out text DiffAR's exact likelihood is level with AR-16B at 1{,}024 tokens and slightly behind at 4{,}096.} Pretraining-final checkpoints; 16 held-out windows per length with 64 tokens visible; per-token NLL (nats) $\pm$ one standard error over windows.}
\label{tab:heldout-nll}
\footnotesize
\renewcommand{\arraystretch}{0.90}
\setlength{\tabcolsep}{2.2pt}
\begin{tabular*}{\columnwidth}{@{\extracolsep{\fill}}lrr@{}}
\toprule
Window length (tokens) & 1{,}024 & 4{,}096 \\
\midrule
AR-16B, teacher forcing & 2.425 $\pm$ 0.063 & 1.789 $\pm$ 0.137 \\
DiffAR, CTF-$k{=}1$ & 2.420 $\pm$ 0.062 & 1.879 $\pm$ 0.125 \\
DiffAR, clean stream & 2.421 $\pm$ 0.062 & 1.853 $\pm$ 0.129 \\
DiffAR, CTF-$k{=}64$ & 2.530 $\pm$ 0.062 & 2.047 $\pm$ 0.122 \\
\midrule
\multicolumn{3}{@{}l}{\emph{Paired difference against AR-16B (nats)}} \\
CTF-$k{=}1$ $-$ AR & $-0.005\pm0.006$ & $+0.090\pm0.035$ \\
clean stream $-$ AR & $-0.004\pm0.005$ & $+0.064\pm0.025$ \\
CTF-$k{=}64$ $-$ AR & $+0.105\pm0.008$ & $+0.258\pm0.055$ \\
\bottomrule
\end{tabular*}

\vspace{2pt}
\begin{minipage}{\linewidth}
\footnotesize
Columns are window lengths. DiffAR rows score the noisy stream unless stated; CTF-$k{=}1$ and CTF-$k{=}64$ are exact likelihoods of the token-refresh and block-refresh models (\S\ref{sec:method-masks}), and the clean stream is an auxiliary next-token head, not the sampled distribution. Paired differences are means over identical windows $\pm$ their standard error.
\end{minipage}
\end{table}

Table~\ref{tab:loss-parity} compares DiffAR-16B's auxiliary clean-stream next-token loss directly with the AR-16B baseline at the same 1.2T token budget; both are pure autoregressive cross-entropies and stay within $1.1\%$ ($1.8303$ vs.\ $1.8106$ over the last 100 iterations; $1.8460$ vs.\ $1.8279$ at the final step). Table~\ref{tab:heldout-nll} evaluates exact held-out negative log-likelihood on 16 $\langle\text{EOD}\rangle$-packed windows scoring positions $[64, 1{,}024)$ and $[64, 4{,}096)$. Under token refresh (CTF-$k{=}1$), DiffAR's sampled noisy stream matches AR-16B at 1{,}024 tokens ($-0.005\pm0.006$ nats, 1~SE) and trails by $0.090\pm0.035$ nats at 4{,}096 tokens. Block refresh (CTF-$k{=}64$) adds a further $0.11$--$0.17$ nats across both lengths.

\subsection{Training Trajectories at 16B}
\label{app:traj}

Figure~\ref{fig:traj} plots both 16B models on the nine pretraining checkpoints they share and extends rightward across the 1.20T divider to the Dolmino midtraining checkpoint (+83.9B tokens). During pretraining, AR-16B crosses the 0-shot \{A--D\} discrimination cliff between 30k and 40k iterations ($43.48\to 48.54$, $+5.06$ points). DiffAR-16B makes the matching $+4.57$-point jump one checkpoint later at 40k--50k ($38.69\to 43.26$), temporarily widening the deficit from $-6.47$ to $-9.85$. Over 50k--143k, DiffAR then gains $+11.56$ points vs.\ $+8.77$ for AR-16B, narrowing the gap to $-1.84$. On a 570-item 0-shot calibration subset (10 per subject), 143k DiffAR places $83.6\%$ noisy ($85.9\%$ clean) mass on \{A,B,C,D\} vs.\ $82.9\%$ for AR. That share rises to $90.9\%$/$90.1\%$ vs.\ $86.7\%$ after Dolmino ($\ge 99.6\%$ under 5-shot) with near-uniform marginal choice priors ($1.3843$ vs.\ $1.3863$ uniform nats), ruling out choice-mass leakage. Dolmino midtraining aligns answer discrimination, closing MMLU to $-0.04$ while widening the six-task lead from $+1.42$ to $+2.66$.

\ificmlshowauthors\else\newpage\fi
\section{Reproducibility Statement}
\label{app:repro}

The implementation builds on public Megatron-Core components (Transformer Engine, FlexAttention, MagiAttention) and the public FineWeb-Edu, Dolma3, and Dolmino corpora, with full hyperparameters and evaluation protocols in Appendix~\ref{app:experimental-details}. \ificmlshowauthors We release the training and inference code with unit tests for the mask semantics, backend parity, and dual-stream loss rules, together with the released checkpoints. The code is available at \url{https://github.com/BellXP/DiffAR} and the checkpoints at \url{https://huggingface.co/BellXP/DiffAR}.\else Training, inference, and evaluation code with unit tests for the mask semantics, backend parity, and dual-stream loss rules are provided in the anonymous supplementary material; checkpoints will be released upon publication.\fi

\ificmlshowauthors
\section{Author Contributions}
\label{app:contributions}

\textbf{Peng Xu} developed the theoretical analysis and the encoding--emission design rule, and initially prototyped blockwise masked-diffusion encoding with a non-autoregressive Q-Former decoder. \textbf{Jingwei Zhang} independently explored pairing a masked-diffusion encoder with a full-sequence autoregressive decoder and initialized the training codebase. Combining both directions, \textbf{Peng Xu} integrated the blockwise architecture into the codebase and optimized training efficiency, while \textbf{Jingwei Zhang} proposed querying the autoregressive decoder with the encoder's noisy-stream representations and executed the decoder-conditioning ablation sweeps. \textbf{Peng Xu} and \textbf{Jingwei Zhang} jointly designed the conditioning ablation study and conducted the 1B and 16B scaling and evaluation experiments, and \textbf{Peng Xu} wrote the paper. \textbf{Jiacheng Sun} supervised the project and provided overall guidance and compute resources.
\fi

\end{document}